\documentclass[10pt,journal,compsoc]{IEEEtran}
\usepackage{amsmath,amssymb,bm,mathtools}
\usepackage{amsthm}
\usepackage{iftex}
\usepackage{cite}
\usepackage[justification=centering]{caption}
\ifPDFTeX
  \usepackage[T1]{fontenc}
  \usepackage[utf8]{inputenc}
  \usepackage{newtxtext}      %
  \usepackage{newtxmath}
\else
  \usepackage{newtxmath}
  \usepackage{fontspec}       %
\fi
\usepackage{algorithm,algpseudocode}
\usepackage{booktabs}
\usepackage{array}
\newcolumntype{L}[1]{>{\raggedright\arraybackslash}p{#1}}
\usepackage{pifont}

\usepackage{graphicx}
\graphicspath{{./}}
\usepackage[caption=false,font=footnotesize]{subfig}
\newlength{\panelwidth}
\newlength{\panelcolgap}
\newlength{\panelrowgap}
\usepackage{xurl}
\usepackage{tikz}
\usetikzlibrary{shapes.symbols,arrows.meta}

\newtheorem{theorem}{Theorem}
\newtheorem{proposition}[theorem]{Proposition}
\newtheorem{lemma}[theorem]{Lemma}
\newtheorem{corollary}[theorem]{Corollary}
\theoremstyle{definition}

\newtheorem{assumption}{Assumption}
\theoremstyle{remark}
\newtheorem{remark}{Remark}

\newcommand{\Z}{\mathbb{Z}}
\newcommand{\calJ}{\mathcal{J}}
\newcommand{\calM}{\mathcal{M}}
\newcommand{\calT}{\mathcal{T}}
\newcommand{\calK}{\mathcal{K}}
\newcommand{\calI}{\mathcal{I}}
\newcommand{\calB}{\mathcal{B}}
\newcommand{\bxi}{\bm{\xi}}

\begin{document}
\title{Dynamic Model Placement for Edge LLM Inference: Benefits and Operating Limits}
\author{Jiaming Cheng,~\IEEEmembership{Student Member,~IEEE,} and Duong Tung Nguyen,~\IEEEmembership{Member,~IEEE}
\thanks{The authors are with the School of Electrical, Computer and Energy Engineering, Arizona State University, Tempe, AZ, USA. Email: \{jiaming, duongnt\}@asu.edu}}

\IEEEtitleabstractindextext{%
\begin{abstract}
Dynamic model placement enables capacity-constrained edge large
language model (LLM) services to reuse GPUs across models with
asynchronous demand peaks, potentially reducing hardware requirements
and cloud offloading costs. However, loading new model instances
consumes network bandwidth, temporarily reduces inference capacity,
and incurs costs that may outweigh the benefits of adaptation.
We characterize the economic value of dynamic placement and
identify the operating conditions governing its effectiveness.
We formulate a joint optimization problem for dynamic model
placement, request routing, cloud offloading, and energy management
that explicitly captures instance-level loading costs and inference
capacity losses. Through theoretical analysis of pooled GPU resources,
we derive capacity thresholds characterizing when dynamic placement
can accommodate model-demand peaks with fewer GPUs than static
placement and establish sufficient economic conditions under which
cloud offloading savings outweigh loading fees and the cost of lost
inference capacity. We develop a rolling-horizon algorithm to
coordinate placement and resource allocation over time.
H100-calibrated, trace-driven experiments with identical period-wise
aggregate GPU demand and initial states demonstrate that temporal
variation in model demand increases median hindsight cost savings
over static placement from below 6\% to over 26\%.
Under observed-period demand, previous-day static placement requires
20--50\% more GPUs at the smallest tested fleet sizes achieving
95\% mean edge-served compute.
The results further reveal that geographical resource pooling
can diminish placement value, while loading overhead and delayed
demand observations limit achievable savings, making simpler
autoscaling policies preferable in certain operating regimes.
\end{abstract}
\begin{IEEEkeywords}
Large language models, edge--cloud computing, dynamic model
placement, GPU resource allocation, LLM inference,
cloud offloading, resource management.
\end{IEEEkeywords}
}

\maketitle

\section{Introduction}\label{sec:intro}

Operators increasingly deploy open-weight large language models (LLMs) on edge infrastructures to reduce latency, satisfy data locality requirements, and avoid cloud inference charges~\cite{edgellm_survey2024,serverlessllm2024}. A capacity-constrained edge GPU fleet may serve multiple LLMs with distinct temporal demand patterns. Coding and conversation workloads exhibit different daily patterns~\cite{stojkovic2025dynamollm}, while BurstGPT records sharp demand bursts~\cite{burstgpt2024} and ServeGen reveals heterogeneous demand patterns across model groups~\cite{servegen2026}. As demand composition changes, one model may experience insufficient inference capacity while GPUs allocated to others remain underutilized. Since LLM serving requires model weights resident in GPU memory, reallocating GPUs across models requires weight loading and startup. Dynamic model placement enables temporal GPU reuse across asynchronous model-demand peaks rather than reserving capacity for each model's individual peak, potentially reducing hardware requirements and cloud offloading costs.

At each decision epoch, the operator determines the number of instances of each LLM to retain or deploy at each edge node, subject to GPU inventory and loading bandwidth constraints. Each instance is an independently serving model copy that may occupy multiple GPUs. Requests are routed to available instances subject to a mean network-delay budget, with remaining demand offloaded to the cloud at a per-request cost. Model placement determines model availability, GPU occupancy, and inference capacity, while geographical routing enables resource pooling across nodes. These decisions are jointly coordinated with grid electricity procurement, renewable energy utilization, and battery dispatch to minimize operating costs.

The fundamental tradeoff arises when GPU resources are scarce. Reallocating GPUs to models experiencing higher demand can reduce cloud offloading costs, but loading new instances consumes bandwidth, incurs fees, and temporarily reduces inference capacity. Removing existing instances may also increase subsequent offloading when demand for displaced models recovers. Dynamic placement is economically beneficial when cloud offloading and energy savings outweigh loading fees and additional offloading caused by loading delays and displaced capacity. Short-lived demand bursts may not justify loading, while delayed observations may cause late deployment or premature capacity removal. Access to already loaded instances at other nodes and sufficient capacity to accommodate individual model-demand peaks can reduce the need for temporal GPU reuse. Thus, placement value depends on GPU scarcity, demand composition, routing flexibility, loading overhead, cloud inference prices, and demand information.

Geographical load balancing coordinates workload allocation and energy management~\cite{greenllm2025,liu2011greening,urgaonkar2011optimal,radovanovic2022carbon,hanafy2024carbonscaler}, while edge service placement addresses service availability, routing, resource constraints, and switching costs~\cite{xu2018joint,poularakis2019joint,wang2017dynamic,zhao2018red,ouyang2018follow}. Our earlier Green-LLM framework~\cite{greenllm2025} uses binary placement without explicitly accounting for the loading overhead of per-instance capacity additions. Recent LLM serving systems improve GPU utilization through resource sharing, efficient loading, and adaptive instance configurations~\cite{serverlessllm2024,li2023alpaserve,duan2024muxserve,zhang2025blitzscale,stojkovic2025dynamollm}. Despite these advances, the relationship among temporal GPU reuse, hardware requirements, and placement economics remains insufficiently understood, particularly under loading overhead and limited demand information.

We therefore investigate the following research question: \emph{When and why does dynamic model placement reduce operating costs and GPU capacity requirements in capacity-constrained edge--cloud LLM infrastructures, and which system parameters govern its effectiveness?} We distinguish potential placement value from savings achievable under practical operating conditions.

Our main contributions are as follows:
\begin{itemize}
    \item \textbf{Modeling:} We formulate a mixed-integer linear program (MILP) jointly optimizing dynamic model placement, request routing, cloud offloading, and energy management. Unlike binary placement, our instance-level formulation captures the bandwidth consumption, loading fees, and inference capacity losses associated with each additional model instance.

    \item \textbf{Theory:} In a pooled reference model, we derive static and dynamic GPU capacity thresholds and establish that comonotone demands eliminate placement value under divisible capacity and equal cloud values per GPU-second, but not necessarily with whole model instances. We further derive sufficient capacity requirements under loading delays and economic break-even conditions accounting for loading fees and lost inference capacity.

    \item \textbf{Algorithm:} We develop a rolling-horizon algorithm accounting for instance-loading overhead and inter-temporal resource coupling, with an instance-dependent additive performance guarantee under exact block data and an a posteriori cost certificate under forecast updates.

    \item \textbf{Evaluation:} H100-calibrated, trace-driven experiments characterize the factors governing placement effectiveness. Controlled hindsight comparisons on BurstGPT and ServeGen, preserving period-wise aggregate GPU demand, model-specific daily GPU work, and initial states, show that temporal variation in model demand increases median savings over static placement from below 6\% to over 26\%. Under observed-period demand, previous-day static requires 20--50\% more GPUs at the smallest tested fleet sizes achieving 95\% mean edge-served compute. Geographical resource pooling can diminish placement value, while loading overhead and delayed observations can make simpler autoscaling policies preferable.
\end{itemize}

\section{Related Work}\label{sec:related}

\noindent\textit{\textbf{LLM serving and GPU resource management.}}
LLM serving systems improve inference throughput through continuous batching and paged memory~\cite{vllm2023}, prefill--decode disaggregation~\cite{zhong2024distserve}, and spatial--temporal GPU sharing~\cite{li2023alpaserve,duan2024muxserve}. DynamoLLM adapts instance counts, model parallelism, and GPU frequency to balance energy efficiency and serving performance~\cite{stojkovic2025dynamollm}; SeaLLM combines service-aware scheduling, shared KV-cache memory, and adaptive placement intervals~\cite{zhao2025seallm}; and Aegaeon enables token-level GPU pooling~\cite{xiang2025aegaeon}. Recent studies address spatio-temporal GPU allocation for distributed inference~\cite{du2026temporal}, workload-aware edge scheduling~\cite{mou2026adaptive}, and cross-model autoscaling under a shared GPU budget~\cite{zhang2026crossmodel}. ServerlessLLM, BlitzScale, and HydraServe accelerate instance loading through locality-aware checkpoint access, host caching and multicast, and overlapping startup stages with distributed weight loading, respectively~\cite{serverlessllm2024,zhang2025blitzscale,lou2026hydraserve}. Other studies address multi-region and multi-cloud deployment~\cite{mao2025skyserve}, cost-efficient serving on heterogeneous GPUs~\cite{griggs2024melange}, and quality--cost-aware model routing~\cite{ong2025routellm}. Complementary to these studies, we characterize when and why temporal GPU reuse through whole-instance placement reduces operating costs and GPU capacity requirements, accounting for GPU scarcity, demand composition, loading overhead, and cloud offloading prices. Faster loading and finer-grained GPU sharing can alter these tradeoffs.

\noindent\textit{\textbf{Dynamic service and model placement.}}
Edge service caching jointly optimizes service availability and request routing~\cite{xu2018joint,poularakis2019joint}, with dynamic approaches incorporating predicted costs~\cite{wang2017dynamic}, switching costs~\cite{zhao2018red}, mobility~\cite{ouyang2018follow}, and correlated demand uncertainty~\cite{cheng2025robust}. AI model caching exploits parameter sharing~\cite{qu2024trimcaching}, while recent work jointly optimizes model caching and inference offloading for collaborative language model services~\cite{xu2026joint}. Broader edge LLM deployment challenges are surveyed in~\cite{edgellm_survey2024}. Unlike binary placement, our formulation couples model availability, GPU occupancy, and inference capacity through integer instance counts, capturing the bandwidth consumption, loading fees, and inference capacity losses of each instance addition~\eqref{eq:thr}--\eqref{eq:load}. Beyond placement optimization, we derive static and dynamic GPU capacity thresholds in a pooled reference model, identify workload conditions governing temporal GPU reuse, and establish sufficient conditions for cloud offloading savings to outweigh loading fees and the cost of lost inference capacity.

\noindent\textit{\textbf{Geographical workload allocation and energy management.}}
Geographical load balancing distributes workloads across datacenters to reduce electricity costs~\cite{qureshi2009cutting}, exploit renewable energy~\cite{liu2011greening}, utilize battery storage~\cite{urgaonkar2011optimal}, reduce carbon emissions~\cite{radovanovic2022carbon}, and exploit workload elasticity~\cite{hanafy2024carbonscaler}. Our earlier Green-LLM framework incorporates binary model availability into geographical workload allocation~\cite{greenllm2025}, while dynamic server right-sizing accounts for switching costs~\cite{lin2013dynamic}. In contrast, we jointly optimize instance-level placement, request routing, cloud offloading, and energy management across capacity-constrained edge nodes, examining how spatial resource pooling through geographical routing affects the economic value of temporal GPU reuse.

Table~\ref{tab:related} summarizes the distinctions between our work and representative research directions.

\begin{table*}[t]
\caption{Comparison with representative research directions.}
\label{tab:related}
\centering
\footnotesize
\setlength{\tabcolsep}{4pt}
\begin{tabular}{@{}lllp{3.2cm}p{3.5cm}@{}}
\toprule
\textbf{Line of work}
& \textbf{Examples}
& \textbf{Decision granularity}
& \textbf{Primary focus}
& \textbf{Analytical emphasis}\\
\midrule

LLM serving and autoscaling
& \cite{li2023alpaserve,stojkovic2025dynamollm,duan2024muxserve,zhang2026crossmodel}
& Instance / finer-grained
& Serving efficiency, GPU sharing, and autoscaling
& Serving performance and resource efficiency\\

Distributed LLM inference
& \cite{du2026temporal,mou2026adaptive,mao2025skyserve}
& Workload / GPU allocation
& Distributed scheduling and load balancing
& Latency, operating cost, and resource utilization\\

Edge service placement
& \cite{wang2017dynamic,zhao2018red,ouyang2018follow,cheng2025robust}
& Service availability
& Dynamic service placement and switching costs
& Placement cost and policy performance\\

Edge AI model caching
& \cite{qu2024trimcaching,xu2026joint}
& Model availability
& Model caching and inference offloading
& Caching efficiency and inference performance\\

Geographical load balancing
& \cite{greenllm2025,liu2011greening,lin2013dynamic}
& Server / model
& Workload allocation and energy management
& Operating cost and resource allocation\\

\midrule
\textbf{This work}
&
& Integer model instances
& Temporal GPU reuse and placement economics
& GPU capacity thresholds, economic break-even conditions, and operating limits\\

\bottomrule
\end{tabular}
\end{table*}

\section{System Model}\label{sec:system}

\begin{figure}[t]
\centering
\includegraphics[width=0.68\columnwidth]{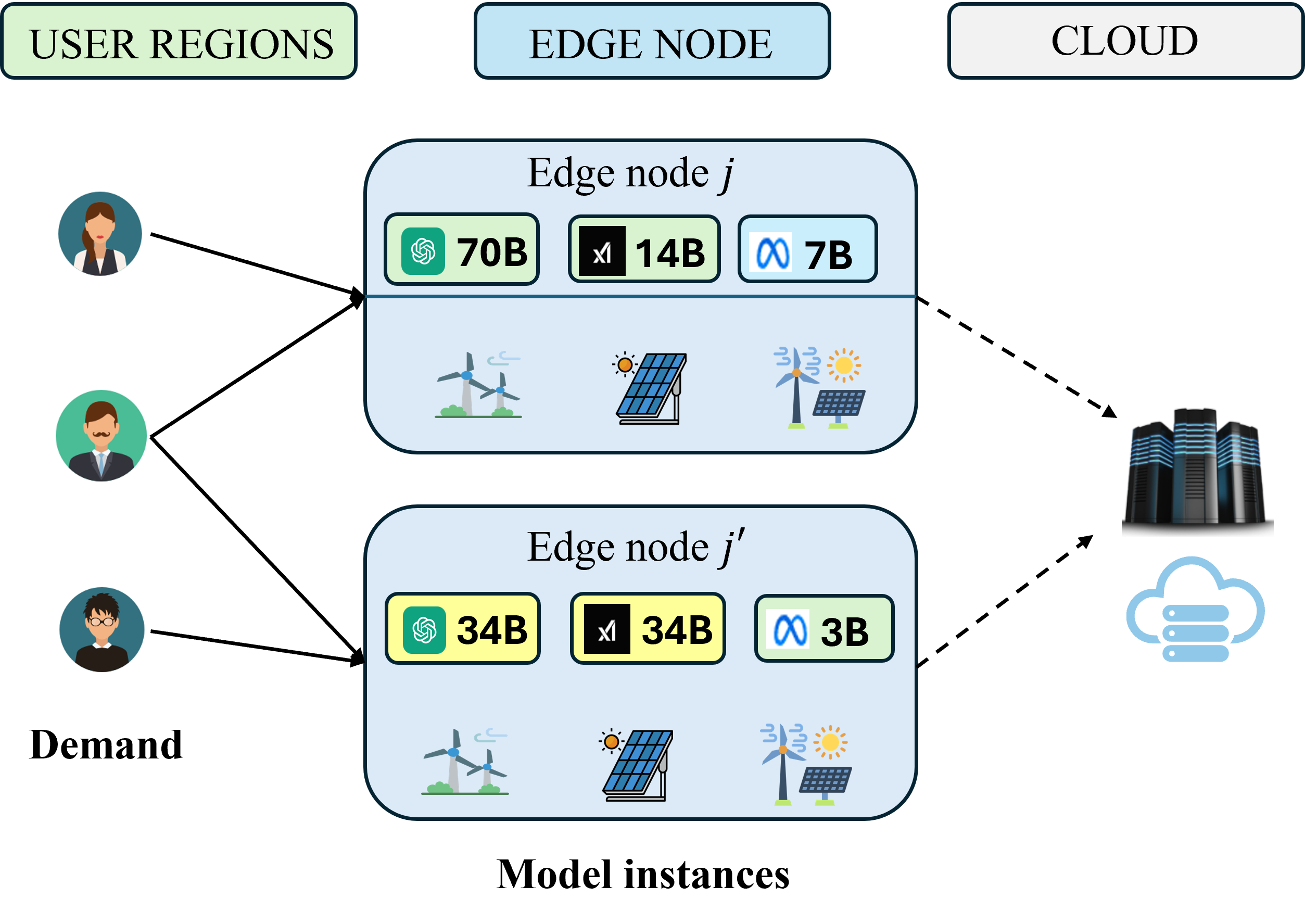}
\caption{Edge--cloud LLM serving with distributed model placement, request routing, and cloud offloading. }
\label{fig:system_model}
\end{figure}

We consider an edge--cloud LLM serving infrastructure with capacity-constrained edge nodes and cloud offloading (Fig.~\ref{fig:system_model}). The planning horizon comprises periods $t\in\calT=\{0,\ldots,T\}$ of duration $\Delta$ seconds. Table~\ref{tab:notation} summarizes the main notation.

\begin{table}[!t]
\caption{Model notation.}\label{tab:notation}
\centering\footnotesize\setlength{\tabcolsep}{3pt}
\begin{tabular}{@{}lL{0.68\columnwidth}@{}}
\toprule
\textbf{Symbol} & \textbf{Meaning}\\
\midrule
\multicolumn{2}{@{}l@{}}{\textbf{Indices and sets}}\\
$i\in\calI,\ j\in\calJ$ & User region and edge node\\
$m\in\calM,\ k\in\calK$ & LLM and GPU type ($\calK_m$ for types compatible with $m$)\\
$t\in\calT$ & Decision period\\
\addlinespace[2pt]
\multicolumn{2}{@{}l@{}}{\textbf{Cost parameters}}\\
$c_m^{\mathrm{off}},\ c^{\mathrm{load}}$ & Cloud offloading price (\$/request) and loading fee (\$/instance)\\
$c_j^{\mathrm{elec},t},\ c^{\mathrm{carb}}$ & Grid electricity (\$/kWh) and carbon (\$/kg) prices\\
$B^{\mathrm{deg}},\ c_k^{\mathrm{rec}}$ & Battery degradation (\$/kWh of throughput) and reconfiguration cost (\$/GPU changed)\\
\addlinespace[2pt]
\multicolumn{2}{@{}l@{}}{\textbf{Decision variables and states}}\\
$r_{j,k,m}^t,\ g_{j,k,m}^t$ & Number of model instances and allocated GPUs\\
$a_{j,k,m}^t$ & Auxiliary count of GPUs loading new instances\\
$y_{j,m}^t,\ \omega_{j,m}^t$ & Model residency and allocation change indicators\\
$x_{i,j,m}^t,\ q_{i,m}^t$ & Fractions of demand routed to edge node $j$ and the cloud\\
$\lambda_{j,m}^t$ & Request rate served at node $j$ (req/s)\\
$p_j^{\mathrm{g},t},\ p_j^{\mathrm{r},t}$ & Grid and renewable power (kW)\\
$p_j^{\mathrm{c},t},\ p_j^{\mathrm{d},t}$ & Battery charging and discharging power (kW)\\
$B_j^t,\ d_{j,m}^t$ & Battery state of charge (kWh) and remaining hold time (periods)\\
\bottomrule
\end{tabular}
\end{table}

\subsection{Workload, Latency Budget, and Cloud Offloading}
\label{subsec:workload}

\noindent\textit{\textbf{1) Models and demand:}}
Each LLM $m\in\calM$ is characterized by its weight size $S^m$ (GB), minimum GPU memory requirement $\underline{\gamma}^m$ (GB), and average input and output token lengths $h^m$ and $f^m$. Requests for model $m$ originate from region $i\in\calI$ at rate $\Lambda_{i,m}^t$ (req/s) in period $t$, determining aggregate demand and its temporal composition across models.

\noindent\textit{\textbf{2) Latency budget:}}
Routing a request for model $m$ from region $i$ to node $j\in\calJ$ incurs propagation and transmission delays:
$D_{i,j}^m=D_{i,j}^{\mathrm{prop}}+(h^m+f^m)\tau/\mathrm{BW}_{i,j}^{\mathrm{link}}$,
where $\tau$ is the number of bytes per token and $\mathrm{BW}_{i,j}^{\mathrm{link}}$ is the link bandwidth (bytes/s). For each region--model pair and period with positive edge-served demand, the conditional mean network delay must not exceed $\bar L$. Subject to capacity, a node with $D_{i,j}^m\le\bar L$ can serve the entire demand of that pair, while more distant nodes can serve a fraction if routing to nearer nodes offsets their higher delays. Thus, tighter delay budgets restrict geographical resource pooling. We refer to nearby nodes sharing demand as \emph{reach groups}. Routing within and across these groups is governed by the mean-delay constraint, not a per-request or end-to-end latency guarantee.

\noindent\textit{\textbf{3) Cloud offloading:}}
Demand not served at the edge is offloaded to the cloud at a model-specific price $c_m^{\mathrm{off}}$ per request, providing an alternative when edge capacity is insufficient, inaccessible under the delay budget, or more costly. The network-delay budget applies only to edge-served requests.

\subsection{GPUs and Model Instances}\label{subsec:replicas}

\noindent\textit{\textbf{1) Model instances:}}
Node $j$ has a fixed inventory of $\bar G_{j,k}$ GPUs of type $k\in\calK$, each with memory capacity $\gamma_k$ and idle power $P_k^{\mathrm{idle}}$. Serving a request for model $m$ consumes marginal energy $\varepsilon^m$ (kW\,s/request). A \emph{model instance} is an independently serving copy of model $m$, deployed on $n_{k,m}:=\lceil\underline{\gamma}^m/\gamma_k\rceil$ type-$k$ GPUs, where $\underline{\gamma}^m$ is the minimum memory requirement of the adopted configuration. Let $\calK_m$ denote the compatible GPU types for model $m$.

Each instance provides capacity $n_{k,m}\theta_k^m$ req/s, where $\theta_k^m$ is the calibrated SLO-feasible instance throughput normalized by its GPU count. The inference service-level objectives (SLOs) concern time to first token (TTFT) and time per output token (TPOT), distinct from the network-delay budget. Instance configurations account for model precision, GPU memory availability, and runtime memory requirements (Section~\ref{subsec:setup}). Capacity is aggregated across independently serving instances without assuming linear throughput scaling with the number of GPUs within an instance.

\emph{Model placement} specifies the number of instances of each LLM at each node, determining both model residency (at least one instance) and inference capacity, unlike binary residency.

\noindent\textit{\textbf{2) Instance loading:}}
Adding an instance of model $m$ requires transferring $S^m$\,GB of weights over node $j$'s loading bandwidth $\mathrm{BW}_j^{\mathrm{load}}$ (GB/s) and initializing the inference engine. The nominal loading time is
$t^{\mathrm{load}}_{j,m}:=t_m^{\mathrm{init}}+S^m/\mathrm{BW}_j^{\mathrm{load}}$,
where $t_m^{\mathrm{init}}$ is the model-specific startup overhead. GPUs allocated to the new instance cannot serve during loading.

Under the single-period loading approximation, a new instance loses a fraction $\ell_{j,m}:=\min\{1,t^{\mathrm{load}}_{j,m}/\Delta\}$ of its first-period inference capacity. Concurrent loads share the node's aggregate loading bandwidth, but the approximation does not explicitly track contention-dependent completion times or unfinished loads across periods. Each instance addition incurs a one-time fee $c^{\mathrm{load}}$ for orchestration and checkpoint access; retained instances incur no additional loading fee. GPU power consumption is accounted for throughout the allocation period, including loading.

\subsection{Energy Supply}\label{subsec:energy}

Each node purchases grid electricity at price $c_j^{\mathrm{elec},t}$ and carbon intensity $e_j^t$ (kg/kWh), with carbon emissions priced at $c^{\mathrm{carb}}$ per kg. Renewable generation is available up to $R_j^t$. Battery operation is characterized by state-of-charge bounds $[\underline B_j,\bar B_j]$, charging and discharging power limits $\bar P_j^{\mathrm{c}}$ and $\bar P_j^{\mathrm{d}}$, efficiencies $\eta^{\mathrm{c}}$ and $\eta^{\mathrm{d}}$, and degradation cost $B^{\mathrm{deg}}$ per kWh of throughput.

We adopt an affine power model comprising allocated-GPU idle power, request-dependent serving power, and fixed cooling load $P_j^{\mathrm{cool}}$. Serving-energy coefficients $\varepsilon^m$ are scenario parameters, and grid power is limited by $\bar P_j^{\mathrm{g}}$. Accounting for idle power only on allocated GPUs assumes that unallocated GPUs avoid this consumption through power management, rather than reflecting measured GPU shutdown behavior.

\section{Problem Formulation}\label{sec:formulation}

\subsection{Decision Variables}\label{subsec:vars}

Let $r_{j,k,m}^t\in\Z_+$ denote the number of instances of model $m$ deployed on type-$k$ GPUs at node $j$ in period $t$, with $g_{j,k,m}^t=n_{k,m}r_{j,k,m}^t$ allocated GPUs. The nonnegative auxiliary variable $a_{j,k,m}^t$ accounts for GPUs allocated to newly loaded instances. Binary variables $\omega_{j,m}^t$ and $y_{j,m}^t$ indicate whether a GPU allocation change for model $m$ at node $j$ is permitted and whether at least one instance of model $m$ is deployed there, respectively.

Routing fractions $x_{i,j,m}^t\in[0,1]$ and cloud offloading fractions $q_{i,m}^t\in[0,1]$ distribute each region's demand, with $\lambda_{j,m}^t=\sum_i x_{i,j,m}^t\Lambda_{i,m}^t$ denoting the request rate of model $m$ served at node $j$. Energy decisions include grid, renewable, charging, and discharging power $p_j^{\mathrm{g},t},p_j^{\mathrm{r},t},p_j^{\mathrm{c},t},p_j^{\mathrm{d},t}\ge0$, and battery state of charge $B_j^t$.

\subsection{Costs and Constraints}\label{subsec:cons}

\noindent\textbf{\textit{Operational cost.}}
The operating cost includes electricity, carbon emissions, battery degradation, instance loading, GPU reconfiguration, and cloud offloading. Let $\Delta_{\mathrm h}:=\Delta/3600$ denote the period length in hours, with power in kW and battery energy in kWh:
\begin{align}\label{eq:cost}
f_t=&\textstyle\sum_{j}\Big[(c_j^{\mathrm{elec},t}+c^{\mathrm{carb}}e_j^t)p_j^{\mathrm{g},t}\Delta_{\mathrm h}+B^{\mathrm{deg}}(p_j^{\mathrm{c},t}+p_j^{\mathrm{d},t})\Delta_{\mathrm h}\nonumber\\
&+\textstyle\sum_{m,k}\big(c^{\mathrm{load}}a_{j,k,m}^t/n_{k,m}+c_k^{\mathrm{rec}}|g_{j,k,m}^t-g_{j,k,m}^{t-1}|\big)\Big]\nonumber\\
&+\textstyle\sum_{i,m}c_m^{\mathrm{off}}q_{i,m}^t\Lambda_{i,m}^t\Delta.
\end{align}
Throughout, sums over $k$ involving model $m$ are restricted to $\calK_m$. Loading fees apply to instance additions, while reconfiguration costs account for both increases and decreases in GPU allocations. We set $c_k^{\mathrm{rec}}=0$ in the evaluation to isolate loading fees and capacity losses. With fixed GPU inventory, the baseline objective excludes hardware acquisition and rental costs; hardware requirements are evaluated separately by varying fleet sizes under a common service target.

\noindent\textbf{\textit{Routing constraints.}}
Demand is distributed among edge nodes and the cloud, subject to the mean network-delay budget, model residency, and each node's aggregate request-transfer bandwidth $\mathrm{BW}_j^{\mathrm{req}}$ (bytes/s):
\begin{subequations}\label{eq:routing_constraints}
\begin{align}
&\textstyle\sum_jx_{i,j,m}^t+q_{i,m}^t=1,\label{eq:demand}\\
&\textstyle\sum_jD_{i,j}^m x_{i,j,m}^t\le\bar L\,(1-q_{i,m}^t),\label{eq:latency}\\
&x_{i,j,m}^t=0\ \text{ if }\ \textstyle\sum_{k\in\calK_m}r_{j,k,m}^t=0,\label{eq:resid}\\
&\textstyle\sum_m(h^m+f^m)\tau\lambda_{j,m}^t\le\mathrm{BW}_j^{\mathrm{req}}.\label{eq:request_bandwidth}
\end{align}
\end{subequations}
For $\Lambda_{i,m}^t>0$ and $q_{i,m}^t<1$, dividing~\eqref{eq:latency} by $1-q_{i,m}^t$ bounds the mean network delay conditional on edge service for each region--model pair and period, rather than imposing a per-request or end-to-end latency guarantee. At zero demand, no request-level mean is defined, and $q_{i,m}^t=1$ is feasible; whenever $q_{i,m}^t=1$, \eqref{eq:demand} forces all edge-routing fractions to zero.

For positive demand, the residency constraint~\eqref{eq:resid} is implied by~\eqref{eq:thr} for integer placements but is retained to strengthen the formulation. Its linearization is $x_{i,j,m}^t\le y_{j,m}^t$, $g_{j,k,m}^t\le\bar G_{j,k}y_{j,m}^t$, and $y_{j,m}^t\le\sum_{k\in\calK_m}r_{j,k,m}^t$.

\noindent\textbf{\textit{Serving capacity with loading.}}
Under the single-period loading approximation, weight transfer and startup reduce usable inference capacity:
\begin{subequations}\label{eq:serving_constraints}
\begin{align}
&\lambda_{j,m}^t\le\textstyle\sum_{k\in\calK_m}\theta_k^m\big(g_{j,k,m}^t-\ell_{j,m}a_{j,k,m}^t\big),\label{eq:thr}\\
&a_{j,k,m}^t\ge g_{j,k,m}^t-g_{j,k,m}^{t-1},\quad a_{j,k,m}^t\ge0.\label{eq:load}
\end{align}
\end{subequations}
With a positive loading fee, minimizing the operating cost ensures $a_{j,k,m}^t=(g_{j,k,m}^t-g_{j,k,m}^{t-1})^+$ at optimality, since reducing excess $a_{j,k,m}^t$ decreases cost and relaxes~\eqref{eq:thr} and~\eqref{eq:load_bandwidth}. At zero fee, an optimal solution satisfying this equality exists, although the auxiliary may be slack. Physical loads are reconstructed from positive integer instance-count increments.

\noindent\textbf{\textit{Inventory, load bandwidth, and hold time.}}
GPU inventory, shared weight-transfer bandwidth, and minimum holding times constrain placement changes:
\begin{subequations}\label{eq:resource_constraints}
\begin{align}
&\textstyle\sum_mg_{j,k,m}^t\le\bar G_{j,k},\label{eq:inv}\\
&\textstyle\sum_{k,m}S^m a_{j,k,m}^t/n_{k,m}\le\mathrm{BW}_j^{\mathrm{load}}\Delta,\label{eq:load_bandwidth}\\
&\textstyle\sum_{t'=t}^{\min\{T,t+T^{\mathrm{hold}}-1\}}\omega_{j,m}^{t'}\le1,\label{eq:hold}\\
&\big|g_{j,k,m}^t-g_{j,k,m}^{t-1}\big|\le\bar G_{j,k}\omega_{j,m}^t.\label{eq:change_indicator}
\end{align}
\end{subequations}
Constraint~\eqref{eq:load_bandwidth} limits aggregate weight transfers within each period without explicitly scheduling instance completion times. Constraints~\eqref{eq:hold} and~\eqref{eq:change_indicator} permit at most one change in a model's GPU allocation at a node within any $T^{\mathrm{hold}}$ consecutive periods. All constraints apply to their corresponding indices.

\noindent\textbf{\textit{Energy balance and storage.}}
Renewable generation, grid purchases, and battery discharge supply GPU idle and request-dependent serving power, cooling, and battery charging:
\begin{subequations}\label{eq:energy_constraints}
\begin{align}
&p_j^{\mathrm{r},t}+p_j^{\mathrm{g},t}+p_j^{\mathrm{d},t}=\textstyle\sum_{k,m}P_k^{\mathrm{idle}}g^t_{j,k,m}\nonumber\\
&\qquad\textstyle+\sum_m\varepsilon^m\lambda^t_{j,m}+P_j^{\mathrm{cool}}+p_j^{\mathrm{c},t},\label{eq:energy}\\
&B_j^{t+1}=B_j^t+\eta^{\mathrm c}p_j^{\mathrm c,t}\Delta_{\mathrm h}-p_j^{\mathrm d,t}\Delta_{\mathrm h}/\eta^{\mathrm d},\label{eq:battery_dynamics}\\
&\underline B_j\le B_j^s\le\bar B_j,\qquad s=0,\ldots,T+1,\label{eq:battery}\\
&p_j^{\mathrm{r},t}\le R_j^t,\qquad p_j^{\mathrm{g},t}\le\bar P_j^{\mathrm g},\label{eq:supply_bounds}\\
&p_j^{\mathrm c,t}\le\bar P_j^{\mathrm c},\qquad p_j^{\mathrm d,t}\le\bar P_j^{\mathrm d}.\label{eq:storage_power}
\end{align}
\end{subequations}
Constraint~\eqref{eq:energy} couples placement, routing, and energy management, while~\eqref{eq:battery_dynamics}--\eqref{eq:storage_power} govern battery dynamics and energy supply limits. State-of-charge bounds include the terminal state $B_j^{T+1}$. Simultaneous charging and discharging are not explicitly prohibited.

\subsection{Consolidated Problem}\label{subsec:full}

Instance loading, holding times, and battery dynamics couple decisions across periods. Let $d_{j,m}^t$ denote the remaining periods during which GPU allocation changes for model $m$ at node $j$ are prohibited at the start of period $t$. Activating $\omega_{j,m}^t$ resets $d_{j,m}^{t+1}$ to $T^{\mathrm{hold}}-1$; otherwise, the counter decreases by one down to zero. A window starting at $t$ imposes $\omega_{j,m}^{t+l}=0$ for $0\le l<d_{j,m}^t$ within the window.
The inherited state is $\bxi_t=((B_j^t)_j,(g_{j,k,m}^{t-1})_{j,k,m},(d_{j,m}^t)_{j,m})$, and the end state is $\bm{\zeta}_t=((B_j^{t+1})_j,(g_{j,k,m}^{t})_{j,k,m},(d_{j,m}^{t+1})_{j,m})$. Given $\bxi_0$ and full-horizon demand and energy inputs, the offline problem is
\begin{align}\label{eq:full}
(P_{0,T}):\quad
&\min\ \textstyle\sum_{t=0}^T f_t\nonumber\\
&\text{s.t.}\ \eqref{eq:routing_constraints}\text{--}\eqref{eq:energy_constraints},\nonumber\\
&\qquad \bxi_{t+1}=\bm{\zeta}_t,\quad \forall t\in\calT,
\end{align}
together with variable definitions, residency linearization, holding-time recursion, and inherited holding-time restrictions, where $r\in\Z_+$, $\omega,y\in\{0,1\}$, $x,q\in[0,1]$, and $a,p\ge0$.

For nonnegative reconfiguration costs, the absolute-value term in~\eqref{eq:cost} is linearized using a nonnegative auxiliary bounding both signed allocation differences, while~\eqref{eq:change_indicator} is equivalent to two linear inequalities. Holding-time restrictions are enforced through~\eqref{eq:hold} and inherited constraints, with counters reconstructed from allocation change indicators. Thus, $(P_{0,T})$ admits a mixed-integer linear programming (MILP) formulation and is NP-hard even with one node, one period, and one GPU type, by reduction from 0--1 knapsack (Appendix~\ref{app:proofs}).

A \emph{static} placement fixes instance counts throughout the horizon, a \emph{periodic} placement fixes them within predetermined blocks, and a \emph{dynamic} placement permits changes at each decision epoch subject to physical constraints. Routing, cloud offloading, and energy dispatch remain adjustable under all three regimes, enabling controlled comparisons of placement flexibility.

\begin{remark}[Instance-level placement couples residency and inference capacity]\label{rem:diff}
Binary service-placement models~\cite{xu2018joint,poularakis2019joint} and our earlier framework~\cite{greenllm2025} separate residency from serving resources. Fixing only residency while allowing capacity additions without loading overhead can underestimate reconfiguration costs. Our integer instance counts couple residency, GPU occupancy, and inference capacity, accounting for weight transfer and lost serving time for every instance addition~\cite{serverlessllm2024,zhang2025blitzscale}.
\end{remark}

\section{Capacity Thresholds and Placement Value}\label{sec:theory}

We characterize the capacity and economic benefits of dynamic model placement, identify workload conditions governing placement value, and examine the effects of integer instance granularity, loading delays, and loading costs.

\subsection{Pooled Reference Model}\label{subsec:window}

We pool a reach group's $G$ same-type GPUs by relaxing latency, routing, per-node inventory, bandwidth, and holding-time constraints. Under Assumption~\ref{asm:frictionless}, nonnegative omitted costs, and no demand leaving the group, this reference model relaxes~\eqref{eq:full} for the group. Let $\Lambda_m^t$, $n_m$, and $\theta_m$ denote aggregate demand, GPUs per instance, and throughput per GPU of model $m$, respectively. Define model-specific GPU demand $u_m^t:=\Lambda_m^t/\theta_m$ and aggregate GPU demand $U^t:=\sum_m u_m^t$. For Corollaries~\ref{cor:friction}--\ref{cor:breakeven}, let $\ell_m:=\max_j\ell_{j,m}$ denote the maximum modeled loading fraction across nodes. The cloud value $v_m:=c_m^{\mathrm{off}}\theta_m$ represents the cloud expenditure avoided per GPU-second of edge inference. If the cloud charges $\pi$ per GPU-second and matches edge throughput, then $c_m^{\mathrm{off}}=\pi/\theta_m$ and $v_m=\pi$ for all models.

\begin{assumption}[Pooled reference with divisible capacity]\label{asm:frictionless}
Instance loading is instantaneous and free (loading losses are ignored, $c^{\mathrm{load}}=0$, and bandwidth and holding-time constraints are relaxed), GPU capacity is divisible across models, and edge energy and reconfiguration costs are excluded.
\end{assumption}

\noindent
This reference model isolates cloud offloading costs to characterize the intrinsic benefits of dynamic placement. The full optimization model retains geographical constraints, integer instance counts, energy costs, and loading overhead.

Let $\mathcal G(G):=\{g\in\mathbb R_+^{|\calM|}:\sum_m g_m\le G\}$. The minimum cloud offloading costs under dynamic and static placement over the horizon are
\begin{subequations}\label{eq:reference_costs}
\begin{align}
C^{\mathrm{dyn}}(G)&:=\Delta\textstyle\sum_{t}\min_{g\in\mathcal G(G)}\sum_m v_m\,(u_m^t-g_m)^+,\label{eq:dyncost}\\
C^{\mathrm{stat}}(G)&:=\Delta\min_{g\in\mathcal G(G)}\textstyle\sum_{t}\sum_m v_m\,(u_m^t-g_m)^+,\label{eq:statcost}
\end{align}
\end{subequations}
where $\Delta$ is measured in seconds and $(x)^+:=\max\{x,0\}$. We define the \emph{placement value} as $\Gamma(G):=C^{\mathrm{stat}}(G)-C^{\mathrm{dyn}}(G)$, representing the potential cloud offloading savings from temporal GPU reuse. Since pooling relaxes geographical and per-node packing constraints, $\Gamma(G)$ does not generally bound placement value in the distributed system or guarantee total operating-cost savings.

\subsection{GPU Capacity Thresholds and Placement Value}

The following theorem characterizes the GPU capacity requirements of static and dynamic placement and identifies workload conditions under which dynamic placement provides no cloud offloading savings in the pooled reference model.

\begin{theorem}[Value of dynamic placement]\label{thm:window}
Under Assumption~\ref{asm:frictionless}, let $v_m>0$ for all $m$. For every $G\ge0$:
\begin{enumerate}
\item[(i)] $0\le\Gamma(G)\le|\calT|\Delta\,G\max_m v_m$.

\item[(ii)] Let $G^{\mathrm{dyn}}:=\max_tU^t$ and $G^{\mathrm{stat}}:=\sum_m\max_tu_m^t$. Then $C^{\mathrm{dyn}}(G)=0\iff G\ge G^{\mathrm{dyn}}$ and $C^{\mathrm{stat}}(G)=0\iff G\ge G^{\mathrm{stat}}$. Thus $\Gamma(G)>0$ on $[G^{\mathrm{dyn}},G^{\mathrm{stat}})$ and $\Gamma(G)=0$ for $G\ge G^{\mathrm{stat}}$. If $G^{\mathrm{dyn}}>0$, then $1\le\kappa:=G^{\mathrm{stat}}/G^{\mathrm{dyn}}\le|\calM|$.

\item[(iii)] If $v_m=\pi$ for all $m$ and there exists a common ordering of periods under which every $u_m^t$ is nondecreasing (\emph{comonotone demands}), then $\Gamma(G)=0$ for all $G\ge0$.
\end{enumerate}
\end{theorem}

\noindent
Theorem~\ref{thm:window} reveals that dynamic placement requires capacity to accommodate peak aggregate GPU demand, whereas static placement requires capacity for the sum of individual model-demand peaks. The interval $[G^{\mathrm{dyn}},G^{\mathrm{stat}})$ identifies a capacity regime in which dynamic placement eliminates cloud offloading while static placement cannot. The ratio $\kappa$ quantifies the capacity premium of static placement, with dynamic placement reducing the capacity required for full edge service by a fraction $1-1/\kappa$ relative to static placement.

\begin{remark}[Capacity-curve shape]
The threshold result does not imply that $\Gamma(G)$ is unimodal. For example, with two model-demand sequences $(0,1,1,2)$ and $(1,0,2,1)$, equal values $v_m=1$, and $\Delta=1$, the placement values at $G=0,1,2,3,4$ are $0,1,0,1,0$, respectively. Capacity decisions should therefore account for the workload-specific placement-value curve.
\end{remark}

\begin{figure}[t]
\centering
\subfloat[Cloud offloading cost]{\includegraphics[width=\panelwidth]{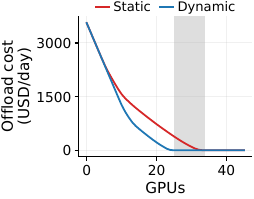}}%
\hspace{\panelcolgap}%
\subfloat[Placement value]{\includegraphics[width=\panelwidth]{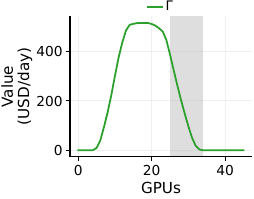}}
\caption{GPU capacity thresholds and placement value on a Synthetic test day. The shaded region indicates $[G^{\mathrm{dyn}},G^{\mathrm{stat}})$.}\label{fig:theory}
\end{figure}

Fig.~\ref{fig:theory} illustrates Theorem~\ref{thm:window} on one Synthetic test day of Section~\ref{sec:eval}, with $G^{\mathrm{dyn}}=25.3$ and $G^{\mathrm{stat}}=33.7$ GPUs. Below $G^{\mathrm{dyn}}$, both placements incur cloud offloading costs, and their difference depends on the workload. On this day, $\Gamma(G)$ peaks at approximately \$514 per day at 17 GPUs, below $G^{\mathrm{dyn}}$.

Part (iii) shows that temporal demand variability, even with changing model shares, does not necessarily create placement value. Under equal cloud values and divisible capacity, comonotone demands yield zero placement value for every fleet size. Thus, the relative timing of model-specific demands, rather than demand variability alone, governs opportunities for temporal GPU reuse.

\subsection{Impact of Instance Granularity and Loading Delays}

We next consider whole model instances by retaining Assumption~\ref{asm:frictionless} except for capacity divisibility. Let $\mathcal R(G):=\{r\in\Z_+^{|\calM|}:\sum_mn_mr_m\le G\}$ and $w_m^t:=\lceil\Lambda_m^t/(n_m\theta_m)\rceil$, where $w_m^t$ denotes the number of instances required to serve model $m$'s demand in period $t$.

Define $C^{\mathrm{dyn}}_{\mathrm{int}}(G)$ and $C^{\mathrm{stat}}_{\mathrm{int}}(G)$ by~\eqref{eq:dyncost}--\eqref{eq:statcost} with $g_m=n_mr_m$ and $r\in\mathcal R(G)$, retaining the actual GPU demands $u_m^t$ in the cost functions. Parts (i)--(ii) of Theorem~\ref{thm:window} continue to hold for the integer-instance placement value, with zero-offloading thresholds
\[
G^{\mathrm{dyn}}_{\mathrm{int}}:=\max_t\sum_mn_mw_m^t,\qquad
G^{\mathrm{stat}}_{\mathrm{int}}:=\sum_mn_m\max_tw_m^t.
\]
We also write $\Gamma(G)$ for $C^{\mathrm{stat}}_{\mathrm{int}}(G)-C^{\mathrm{dyn}}_{\mathrm{int}}(G)$ when considering whole instances. However, part (iii) does not generally extend: integer instance granularity alone can create positive placement value even under comonotone demands (Appendix~\ref{app:proofs}). This distinction is particularly relevant to LLM serving, where heterogeneous model memory requirements create indivisible GPU allocation units and model-dependent capacity fragmentation.

The preceding thresholds assume instantaneous loading. Deploying additional instances temporarily reduces inference capacity, motivating the following loading-aware capacity requirements.

\begin{corollary}[Full edge service with loading delays]\label{cor:friction}
Consider the pooled integer-instance reference without bandwidth or holding-time constraints. Let $0\le\ell_m\le1$ and let $r^{-1}$ be feasible and
fully loaded, with $r_m^{-1}\ge w_m^0$. Set $w_m^{-1}=w_m^0$ and $w_m^{T+1}=w_m^T$. Full edge service is feasible under either condition:
\begin{subequations}\label{eq:loading_thresholds}
\begin{align}
G&\ge G^{\mathrm{dyn}}_{\mathrm{pre}}:=\max_t\sum_mn_m\max\{w_m^t,w_m^{t+1}\},\label{eq:preload_threshold}\\
G&\ge\max_t\sum_mn_m\Big\lceil w_m^t+\frac{\ell_m(w_m^t-w_m^{t-1})^+}{1-\ell_m}\Big\rceil.\label{eq:immediate_threshold}
\end{align}
\end{subequations}
Condition~\eqref{eq:preload_threshold} requires one-period
demand look-ahead, whereas~\eqref{eq:immediate_threshold}
uses same-period loading and requires $\ell_m<1$ for all $m$.
\end{corollary}

\noindent
Corollary~\ref{cor:friction} identifies two mechanisms for compensating for loading-induced capacity losses: preloading reserves capacity for upcoming demand, whereas same-period loading provisions additional instances to compensate for reduced first-period inference capacity. These thresholds are sufficient rather than necessary and exclude bandwidth and holding-time restrictions. Condition~\eqref{eq:preload_threshold} also holds for $\ell_m=1$ under the single-period loading approximation, whereas~\eqref{eq:immediate_threshold} requires $\ell_m<1$.

\subsection{Economic Break-Even Conditions}

Although dynamic placement can reduce cloud offloading, the resulting savings may not justify instance-loading overhead. The following result accounts for both direct loading fees and lost inference capacity.

\begin{corollary}[Economic break-even with loading costs]\label{cor:breakeven}
Consider the pooled integer-instance reference with loading fees $c^{\mathrm{load}}\ge0$ and loading fractions $0\le\ell_m\le1$, but without bandwidth and holding-time constraints or edge energy and GPU reconfiguration costs. Let $c_m^{\mathrm{off}}\ge0$, let $r^{-1}$ be feasible and fully loaded, and let $r=(r^t)$ satisfy budget $G$. Denote its frictionless cloud offloading cost by $C_r$ and define $N_m:=\sum_{t=0}^T(r_m^t-r_m^{t-1})^+$. Let $C^{\mathrm{stat}}_{\mathrm{int}}(G)$ be the minimum static integer-instance offloading cost defined above. The minimum cost of executing $r$ from $r^{-1}$, including cloud offloading and loading fees, is lower than that of every static integer-instance placement within budget $G$, regardless of its feasible initial allocation, if
\begin{align}\label{eq:breakeven}
C^{\mathrm{stat}}_{\mathrm{int}}(G)-C_r>\textstyle\sum_mN_m\big(c^{\mathrm{load}}+v_mn_m\ell_m\Delta\big).
\end{align}
\end{corollary}

\noindent
The left-hand side of~\eqref{eq:breakeven} represents the potential cloud offloading savings of schedule $r$, while the right-hand side upper-bounds its loading overhead, including direct loading fees and the worst-case cloud expenditure associated with lost inference capacity. A positive difference between these sides certifies that executing $r$ with minimum cloud offloading cost is economically preferable to every static placement in the pooled reference model. A nonpositive difference is inconclusive because loading-induced offloading costs are conservatively bounded.

For a frictionless per-period optimal schedule, this difference provides a lower bound on the hindsight savings achievable by executing that schedule with loading losses and fees while minimizing cloud offloading costs. The diagnostic in Section~\ref{subsec:eval_theory} starts from its first allocation ($r^{-1}=r^0$), thereby excluding initial loading costs. This diagnostic is specific to the pooled reference model and does not guarantee savings for the rolling-horizon controller.

The proofs of Theorem~\ref{thm:window} and Corollaries~\ref{cor:friction}--\ref{cor:breakeven} are provided in Appendix~\ref{app:proofs}.

\section{Placement Controllers}\label{sec:algorithm}

\subsection{Rolling-Horizon Optimization}\label{subsec:rh}

The rolling-horizon controller restricts~\eqref{eq:full} to periods $t,\ldots,t+W_t-1$, where $W_t:=\min\{W,T-t+1\}$, using the inherited state $\bxi_t$, current-period inputs, and forecasts for subsequent periods. It solves the window problem and implements the first-period placement, routing, offloading, and energy decisions (Algorithm~\ref{alg:rh}).

In the observed-period replay, the controller receives realized current-period processed demand and energy inputs; only subsequent periods are forecast. Demand forecasts scale current demand componentwise according to the previous day's profile:
$\hat\Lambda^{t'}=\Lambda^t\operatorname{clip}_{[0.5,2]}(\Lambda_{\mathrm{prev}}^{t'}/\max\{\Lambda_{\mathrm{prev}}^t,10^{-6}\})$.
These forecasts use no subsequent observations of the processed demand sequence, although preprocessing for some traces uses future raw arrivals (Section~\ref{subsec:setup}). Future electricity prices, carbon intensities, and renewable generation are generated by perturbing realized values under a prescribed error model shared across policies (Appendix~\ref{app:controller_details}). Section~\ref{subsec:past_only} evaluates placement using only demand reported before each decision.

\subsection{Safeguarded Control and Performance Guarantees}\label{subsec:guarantee}

Building on constrained block optimization~\cite{glomb2022rolling}, we develop a safeguard accounting for inherited battery states, model instance counts, and remaining holding times. Partition the horizon into disjoint consecutive blocks $\mathcal B$, each containing at most $W$ periods.

\begin{assumption}[Feasible extension]\label{asm:rh}
Cloud offloading is unrestricted, inherited states satisfy the inventory and battery bounds, and
\begin{align}\label{eq:grid_extension}
\bar P_j^{\mathrm g}\ge P_j^{\mathrm{cool}}+\textstyle\sum_kP_k^{\mathrm{idle}}\bar G_{j,k}\quad\forall j.
\end{align}
\end{assumption}

\noindent
This assumption permits extending any feasible plan by retaining its final instances, offloading all requests, maintaining battery charge, and supplying idle and cooling power from the grid.

For block $B$, let $L_B$ be a certified solver lower bound on the free-start relaxation. The relaxation allows the initial battery charge to vary within its state-of-charge bounds, bounds each inherited GPU allocation individually by its node's inventory, and sets inherited holding times to zero. Let $U_B(\bxi_B)$ be the cost of any feasible block plan from the actual inherited state. Define
\begin{align}\label{eq:alpha}
\alpha_B:=U_B(\bxi_B)-L_B\ge0.
\end{align}
Both problems retain loading, bandwidth, and within-block holding-time constraints. The allowance $\alpha_B$ accounts for inherited-state restrictions and solver optimality gaps.

\begin{lemma}[Block lower bounds]\label{lem:steer}
The free-start bounds computed using realized data satisfy $\sum_{B\in\calB}L_B\le z^\star_{0,T}$, where $z^\star_{0,T}$ is the full-horizon offline optimum.
\end{lemma}

\begin{theorem}[Instance-dependent additive guarantee]\label{thm:additive}
Under Assumption~\ref{asm:rh}, use realized data in the block problems and in-block portions of optimization windows. Each window covers all remaining periods of its current block, and implemented decisions follow the modeled state transitions. For $\delta_B\ge0$, impose
$F_B+\sum_{s\in B:\,s\ge t}f_s\le U_B(\bxi_B)+\delta_B$
in each window starting at $t\in B$, where $F_B$ is the cumulative implemented cost in block $B$. The first window of each block is feasible, and implementing the first period of a feasible plan preserves feasibility of the next window within $B$. If every solve returns a feasible budget-constrained plan, then
\begin{align}\label{eq:additive}
\textstyle\sum_tf_t\le z^\star_{0,T}+\sum_{B\in\calB}(\alpha_B+\delta_B).
\end{align}
\end{theorem}

\noindent
The guarantee does not require optimal block or window solutions. Under forecast updates, let $\hat L_B$ and $\hat U_B$ denote the block-start lower bound and feasible inherited-start plan cost, respectively, with $\hat\alpha_B:=\hat U_B-\hat L_B$ and budget $\beta_B:=\hat U_B+\delta_B$. Let $C_B$ be the realized block cost and $R_B:=(C_B-\beta_B)^+$ the realized budget excess.

\begin{proposition}[Forecast and fallback accounting]\label{prop:forecast}
For any executed schedule with well-defined realized costs, feasible block-start plans, and certified lower bounds, compute $\hat L_B,\hat U_B$ at its block starts and $L_B$ using realized data. With or without enforcing the safeguard budget,
\begin{align}\label{eq:forecast}
\textstyle\sum_tf_t\le z^\star_{0,T}
+\sum_{B\in\calB}\big[\hat\alpha_B+\delta_B
+(\hat L_B-L_B)^++R_B\big].
\end{align}
\end{proposition}

\begin{remark}[Scope of the performance certificate]\label{rem:scope}
Proposition~\ref{prop:forecast} bounds the computable certificate $\sum_B(C_B-L_B)\ge\sum_tf_t-z^\star_{0,T}$, which upper-bounds the optimality gap for physically feasible schedules. The term $(\hat L_B-L_B)^+$ can reflect forecast discrepancies and differences in solver gaps. Since realized data are required, the certificate provides an a posteriori assessment rather than an a priori guarantee under forecast uncertainty.
\end{remark}

\noindent
The proofs are in Appendix~\ref{app:proofs}. The optional safeguard accepts a solver-feasible incumbent. If the guarded solve returns none, it retries once with the same state, forecasts, and physical constraints, removing only the cost budget. The replay stops before committing a decision if that retry returns no incumbent. Appendix~\ref{app:controller_details} gives the solver acceptance rules.

\begin{algorithm}[t]
\caption{Rolling-horizon model instance placement}\label{alg:rh}
\begin{algorithmic}[1]
\small
\Require Window $W$, forecaster, initial state $\bxi_0$; optional slack $\delta_B\ge0$, schedule, and penalty $c^{\mathrm{dev}}$
\For{$t=0,1,\ldots,T$}
  \State Obtain current inputs and forecasts; $W_t\gets\min\{W,T-t+1\}$
  \If{safeguard and $t$ starts block $B$}
    \State Compute feasible plan cost $\hat U_B$ and finite bound $\hat L_B$
    \State \textbf{If} either is unavailable, \textbf{return} solver failure
    \State Set $\beta_B\gets\hat U_B+\delta_B$, $F_B\gets0$
  \EndIf
  \State Form window problem $\mathcal P$ from $\bxi_t$; add $c^{\mathrm{dev}}\sum|r-r^{\mathrm{sched}}|$ if a schedule is given
  \If{safeguard}
    \State Add $F_B+\sum_{s\in B:\,s\ge t}f_s\le\beta_B$ to $\mathcal P$
  \EndIf
  \State Solve $\mathcal P$
  \If{safeguard and no feasible incumbent returned}\label{alg:fb1}
    \State Remove only the cost budget and solve once more\label{alg:fb2}
  \EndIf
  \If{no acceptable plan is available}
    \State \Return solver failure before committing a decision
  \EndIf
  \State Commit first-period decisions of the feasible plan; $\bxi_{t+1}\gets\bm\zeta_t$
  \If{safeguard}
    \State $F_B\gets F_B+f_t$; if $t$ ends $B$, set $R_B\gets(F_B-\beta_B)^+$
  \EndIf
\EndFor
\end{algorithmic}
\end{algorithm}

\subsection{Implementation and Computational Complexity}

The optional two-timescale variant prepares hourly instance schedules from historical demand and penalizes deviations during rolling-horizon optimization at $c^{\mathrm{dev}}$ per instance-period. This decision-only penalty is excluded from reported operating costs.

A window of $W$ periods contains $W|\calJ|\sum_m|\calK_m|$ instance-count variables, $2W|\calJ||\calM|$ binary indicators, and $W|\calI||\calJ||\calM|$ edge-routing variables, plus offloading, loading, and energy variables. The formulation size grows polynomially with system dimensions, although solving the MILP remains NP-hard. The safeguard adds two solves per block, while the two-timescale
variant adds one planning problem per hour
(Appendix~\ref{app:controller_details}).

Across the four original workloads, mean amortized controller runtime ranges from 0.31 to 0.60\,s per 15-minute period, including forecasting, model construction, optimization, and state updates (Appendix~\ref{subsec:eval_runtime}).

\section{Performance Evaluation}\label{sec:eval}

H100-calibrated, trace-driven experiments investigate how demand composition, GPU scarcity, routing flexibility, loading overhead, reporting delays, and placement update intervals govern operating costs and GPU capacity requirements.

\subsection{Experimental Setup}\label{subsec:setup}

We solve the replay MILPs using Gurobi.\footnote{Gurobi Optimizer, \url{https://docs.gurobi.com/projects/optimizer/en/current/}.} Independent validation reconstructs costs and checks physical constraints across 11,244 original-cohort policy-day trajectories (Appendix~\ref{app:rerun_protocol}).

\noindent\textbf{\textit{Testbed calibration.}}
We calibrate inference capacity and loading times on two 80\,GB H100 SXM GPUs running the vLLM~0.32.0 V1 engine~\cite{vllm2023}. The 70B, 34B, and 7B slots use Qwen2.5-72B-Instruct with two-way tensor parallelism, Qwen2.5-Coder-32B-Instruct, and Qwen2.5-7B-Instruct, respectively. For each model we select the highest tested Poisson offered rate with 90th-percentile TPOT and TTFT at most 50\,ms and 1\,s, respectively, at the token lengths in Table~\ref{tab:calibration}. The 34B slot uses 8-bit floating-point (FP8) weights to free more cache memory. The other slots use bfloat16 (BF16). Loading time averages two isolated restarts from process launch through a one-token completion, with cached compilation and the weights reread from storage. Each measured load finishes within one period.

\begin{table}[t]
\caption{H100 model configurations, inference capacities, and measured restart times. Load fractions are rounded from the replay inputs.}\label{tab:calibration}
\centering\footnotesize\setlength{\tabcolsep}{2.5pt}
\begin{tabular}{@{}llrrrrr@{}}
\toprule
\textbf{Slot} & \textbf{Model (Qwen2.5)} & \shortstack{\textbf{In/out}\\\textbf{tokens}} & $n_m$ & \shortstack{$\theta_m$\\(req/s/GPU)} & \shortstack{\textbf{Load}\\\textbf{time}} & $\ell_m$\\
\midrule
70B & 72B, BF16 & 256/512 & 2 & 1.0 & 313.05\,s & 0.35\\
34B & Coder-32B, FP8 & 512/1024 & 1 & 3.0 & 141.60\,s & 0.16\\
7B & 7B, BF16 & 128/256 & 1 & 60.0 & 113.45\,s & 0.13\\
\bottomrule
\end{tabular}
\end{table}

\noindent\textbf{\textit{Edge infrastructure.}}
We simulate four H100-equipped edge nodes serving three user regions, with propagation delays of 5--18\,ms to each region's two nearest nodes and 20--35\,ms to the remaining nodes. The 20\,ms mean-delay budget permits partial routing to distant nodes. Each node has renewable generation, cooling, battery storage, and a synthetic time-of-use electricity price profile. Renewable output, cooling, battery ratings, and grid power limits scale with installed GPU inventory (Table~\ref{tab:params}). Battery capacities are $(12.5,9.375,7.5,9.375)$\,kWh per installed GPU across nodes, with initial and minimum states of charge (SOCs) of 50\% and 10\%, respectively. The daily objective imposes neither terminal-SOC restoration nor salvage value; acquisition and replenishment of initial charge lie outside the accounting horizon.

\begin{table}[t]
\caption{Evaluation parameters for the original workload cohort.}\label{tab:params}
\centering\footnotesize\setlength{\tabcolsep}{3pt}
\begin{tabular}{@{}ll@{}}
\toprule
\textbf{Parameter} & \textbf{Value}\\
\midrule
Horizon; period $\Delta$ & 24\,h; 15\,min\\
Window $W$; hold time $T^{\mathrm{hold}}$ & 6 periods (1.5\,h); 3 periods\\
Nodes; regions & 4; 3\\
Mean-delay budget $\bar L$ & 20\,ms\\
GPU & H100, 80\,GB; 0.15\,kW idle\\
Battery & 7.5--12.5\,kWh/GPU (node-specific)\\
Grid price; carbon price & \$0.01--\$1.09/kWh; \$0.10/kg\\
Cloud price & \$4.79/H100-h at 50\% utilization\\
Loading fee $c^{\mathrm{load}}$ & \$0.10 per instance addition\\
\bottomrule
\end{tabular}
\end{table}

\noindent\textbf{\textit{Original workload cohort.}}
We evaluate Synthetic (15 days), Azure~\cite{stojkovic2025dynamollm} (3 days), WildChat~\cite{zhao2024wildchat} (12 days), and BurstGPT~\cite{burstgpt2024} (46 days). The original replay observes current-period processed demand. Recorded traces are normalized by model and day to isolate within-day demand patterns; four-bin smoothing for WildChat and BurstGPT includes up to 30 minutes of future arrivals. In contrast, ServeGen and Chutes use training-fitted scaling preserving cross-day demand variation. Section~\ref{subsec:past_only} evaluates delayed reports. Appendix~\ref{app:rerun_protocol} and Supplementary Fig.~\ref{fig:shapes} detail preprocessing and demand profiles.

With fixed inventory within each workload, the pooled fleet lies below $G^{\mathrm{dyn}}$ on 45 of 76 days, within $[G^{\mathrm{dyn}},G^{\mathrm{stat}})$ on eight days, and at or above $G^{\mathrm{stat}}$ on 23 days. These divisible-capacity thresholds exclude geographical, integer-instance, loading, and holding-time constraints (Supplementary Table~\ref{tab:instances}).

\noindent\textbf{\textit{Additional production workloads.}}
ServeGen~\cite{servegen2026} provides 162, 109, and 43 clients for anonymous large, medium, and small model groups, respectively. We aggregate all clients within each group and integrate their 10-minute rates into 15-minute bins, preserving arrival volume. The groups map to the calibrated 70B, 34B, and 7B slots, transferring arrival patterns rather than serving performance. One scaling factor per slot is fitted on the first three days to match the original workload means; all 11 remaining days are evaluated without daily renormalization or smoothing. All modeling choices, including six GPUs per node, are fixed before testing, preserving cross-day variations in demand volume and model composition. Relative timestamp grids are treated as aligned, although their absolute common clock is unverified. Supplementary Table~\ref{tab:instances} and Section~\ref{subsec:eval_extended} report further results. We also evaluate 21 Chutes test days~\cite{nixon2026year} using training-fitted scaling (Appendix~\ref{app:chutes_complete}). The six workloads comprise 108 test days under their respective replay protocols.

\noindent\textbf{\textit{Pricing.}}
We fix the reference serverless H100 tariff at \$4.79/h based on RunPod pricing\footnote{RunPod GPU cloud pricing, \url{https://www.runpod.io/pricing}.} and assume 50\% utilization to account for cold starts and idle timeouts. At \$9.58 per H100-hour of inference work, the offloading prices are approximately \$0.0027, \$0.00089, and \$0.000044 per request for the 70B, 34B, and 7B slots. We vary the tariff and test per-token application programming interface (API) prices\footnote{Together AI serverless inference pricing, \url{https://www.together.ai/pricing}.} as fixed experimental inputs. We also vary the default \$0.10 loading fee per instance addition.

\noindent\textbf{\textit{Baselines.}}
We compare the following placement policies:
\begin{itemize}
\item \emph{Dynamic}: The rolling-horizon controller of Section~\ref{sec:algorithm}, observing current-period processed demand in the original replay.

\item \emph{Previous-day static}: Fixed daily placement optimized using previous-day demand without additional headroom.

\item \emph{Hindsight static}: Fixed daily placement optimized using realized test-day demand. Hindsight dynamic uses the same demand and constraints but permits period-boundary placement changes.

\item \emph{Reactive autoscaling}: A reference heuristic motivated by existing serving systems~\cite{serverlessllm2024}\footnote{Knative Serving, \url{https://knative.dev/docs/serving/autoscaling}.} that sizes instances every 15 minutes from observed demand without headroom, granting GPUs by avoided cloud cost per GPU. Instances are packed within reach groups using a 70B reference model (34B for Chutes) and repaired under common holding-time, inventory, and loading constraints.

\item \emph{Forecast-aware autoscaling}: Uses peak forecast demand over the holding time, adds instances only when avoided cloud costs cover loading fees and lost inference capacity, and retains idle instances until their GPUs are needed. A 1\,$\mu$s reach tolerance joins all four nodes. Both autoscalers are matched reference heuristics, with the forecast-aware rule evaluated in Section~\ref{subsec:past_only}.

\item \emph{Block re-planning}: Reoptimizes placement at 1--24-hour block boundaries using current forecasts, fixing instance counts within each block.

\item \emph{Historical hourly planning}: Optimizes hourly placements without additional headroom using previous-day demand (\emph{previous-day hourly}) or the mean of up to seven preceding retained days (\emph{multi-day hourly}). Block problems inherit execution states. The two-timescale variant permits penalized deviations from historical schedules.
\end{itemize}

Supplementary Table~\ref{tab:policy_spec} details policy information, update intervals, and execution conditions. Within each replay, paired policies share initial instances, battery states, GPU inventory, holding times, loading fees, and loading constraints. Original-replay historical plans use realized energy inputs and execute under common forecast errors; the battery and loading controls use common initial energy forecasts (Appendix~\ref{app:operational_controls}).

\noindent\textbf{\textit{Performance metrics.}}
\emph{Total operating cost} includes electricity, carbon, battery degradation, instance loading, and cloud offloading, excluding GPU acquisition and rental costs. Paired cost comparisons use identical installed inventories; hardware requirements are compared separately using the smallest tested fleets achieving a common service target. \emph{Edge-served compute} measures the fraction of offered GPU-time workload served at the edge under the mean network-delay constraint, assigning a 70B request 60 times the weight of a 7B request. \emph{Request coverage} is the unweighted edge-served request fraction. Daily percentage savings are $100(C_{\mathrm{base}}-C_{\mathrm{dyn}})/C_{\mathrm{base}}$, where $C_{\mathrm{dyn}}$ and $C_{\mathrm{base}}$ denote dynamic and comparator costs. We report median paired daily savings, interquartile ranges, and the number of days with savings exceeding 0.1\%. Service shares, loading counts, capacity thresholds, and hardware requirements use across-day means unless otherwise specified; median diagnostics and aggregate-cost comparisons are identified explicitly.

\subsection{Economic and Hardware Benefits}\label{subsec:eval_cost}

\begin{figure}[t]
\centering
\subfloat[Synthetic: dynamic]{\includegraphics[width=\panelwidth]{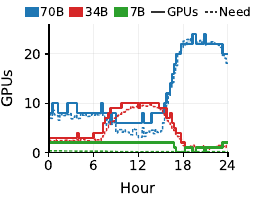}}%
\hspace{\panelcolgap}%
\subfloat[Synthetic: static]{\includegraphics[width=\panelwidth]{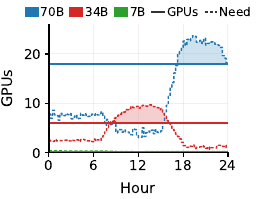}}\par\vspace{\panelrowgap}
\subfloat[BurstGPT: dynamic]{\includegraphics[width=\panelwidth]{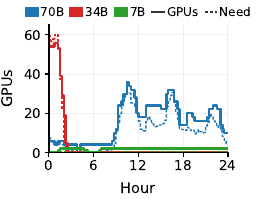}}%
\hspace{\panelcolgap}%
\subfloat[BurstGPT: static]{\includegraphics[width=\panelwidth]{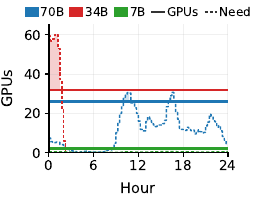}}
\caption{Pooled GPU allocations (solid) and GPU demand (dashed) by model. Shading indicates nominal capacity shortfalls.}\label{fig:example}
\end{figure}

Fig.~\ref{fig:example} illustrates temporal GPU reuse. On Synthetic, dynamic placement reallocates GPUs from 34B to cover the evening 70B peak. Previous-day static reserves 18 GPUs for 70B and six for 34B, offloading all 7B demand and part of the 34B peak. On BurstGPT, we select the day with the largest pooled divisible-capacity placement value at the headline fleet size. Dynamic placement expands 34B capacity for the early burst and later reallocates GPUs to 70B. It saves 64.36\% over previous-day static, which retains 32 GPUs for 34B. Loading and routing constraints can increase offloading beyond the nominal shortfalls shown.

\begin{figure}[t]
\centering
\subfloat[Original test days]{\includegraphics[width=\panelwidth]{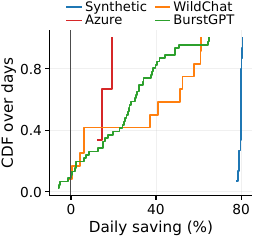}}%
\hspace{\panelcolgap}%
\subfloat[Demand composition and capacity]{\includegraphics[width=\panelwidth]{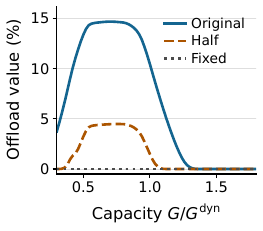}}
\caption{Distribution of paired daily savings over previous-day static (a) and mean pooled placement value on Synthetic relative to full offloading cost (b), under fixed, half-strength, and original demand-share variation.}\label{fig:cdf}
\end{figure}

\noindent\textbf{\textit{Operating cost savings.}}
Cloud offloading costs account for the largest reductions among median cost components, and additional loading fees are small by comparison (Table~\ref{tab:breakdown}). Across the four original workloads, median daily savings over previous-day static range from 14.78\% to 79.82\%, with savings above 0.1\% on 70 of 76 test days (Table~\ref{tab:headline}). Savings vary more widely on WildChat and BurstGPT than on Synthetic, where the model mix changes more regularly (Fig.~\ref{fig:cdf}(a)).

\noindent\textbf{\textit{Placement value under scarce capacity.}}
With observed-period BurstGPT demand and eight GPUs per node, dynamic placement achieves median daily savings of 28.62\% over hindsight static. Savings diminish as static placement accommodates more individual model-demand peaks (Fig.~\ref{fig:fleet}).

\noindent\textbf{\textit{ServeGen and Chutes.}}
Dynamic placement achieves median daily savings of 19.22\% over hindsight static on ServeGen. A single model dominates demand on Chutes~\cite{nixon2026year}, limiting opportunities for temporal reuse. Mean daily savings over hindsight static are 1.38\% (Appendices~\ref{app:rerun_protocol} and~\ref{app:chutes_complete}).

\begin{table}[t]
\caption{Median daily operating-cost components (\$), dynamic / previous-day static. ServeGen uses training-fitted scaling. Component medians need not sum to the median total.}\label{tab:breakdown}
\centering\footnotesize\setlength{\tabcolsep}{2.5pt}
\resizebox{\columnwidth}{!}{%
\begin{tabular}{@{}lrrrrr@{}}
\toprule
\textbf{Component} & \textbf{Synth.} & \textbf{Azure} & \textbf{WildChat} & \textbf{BurstGPT} & \textbf{ServeGen}\\
\midrule
Electricity & 29.94 / 30.92 & 20.77 / 20.52 & 33.42 / 35.27 & 67.43 / 73.11 & 30.77 / 31.48\\
Carbon & 23.41 / 24.33 & 16.71 / 16.59 & 26.73 / 28.14 & 54.26 / 58.84 & 23.74 / 24.30\\
Battery degradation & 2.26 / 2.32 & 1.67 / 1.69 & 2.55 / 2.59 & 5.30 / 5.50 & 2.17 / 2.20\\
Instance loading & 3.40 / 0.00 & 2.10 / 0.00 & 4.40 / 0.00 & 10.40 / 0.00 & 4.90 / 0.00\\
Cloud offloading & 49.34 / 485.12 & 399.10 / 469.71 & 4.36 / 84.99 & 26.81 / 113.59 & 15.32 / 66.67\\
\midrule
Total & 109.47 / 544.11 & 440.14 / 508.32 & 74.08 / 154.14 & 167.68 / 249.34 & 74.62 / 124.28\\
\bottomrule
\end{tabular}}
\end{table}

\begin{table}[t]
\caption{Dynamic versus previous-day static. The interquartile range (IQR) describes paired daily percentage savings. Edge compute is the mean edge-served share (dynamic / static). Days won have savings above 0.1\%.}\label{tab:headline}
\centering\footnotesize\setlength{\tabcolsep}{2.5pt}
\begin{tabular}{@{}lrrrrrr@{}}
\toprule
\textbf{Trace} & \textbf{Days} & \shortstack{\textbf{Median}\\\textbf{(\%)}} & \shortstack{\textbf{IQR}\\\textbf{(\%)}} & \shortstack{\textbf{Median}\\\textbf{(\$/day)}} & \shortstack{\textbf{Edge compute}\\\textbf{(\%)}} & \shortstack{\textbf{Days}\\\textbf{won}}\\
\midrule
Synthetic & 15 & 79.82 & 79.38--80.11 & 434.34 & 98.54 / 86.23 & 15\\
Azure & 3 & 14.78 & 13.83--17.01 & 76.30 & 89.03 / 86.71 & 3\\
WildChat & 12 & 39.03 & 5.62--53.85 & 64.19 & 96.51 / 93.89 & 11\\
BurstGPT & 46 & 26.50 & 9.62--36.82 & 65.88 & 97.45 / 94.73 & 41\\
\midrule
ServeGen & 11 & 24.53 & 22.96--47.59 & 44.96 & 99.43 / 97.17 & 11\\
\bottomrule
\end{tabular}
\end{table}

\begin{figure}[t]
\centering
\subfloat[Diurnal workloads]{\includegraphics[width=\panelwidth]{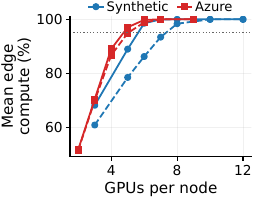}}%
\hspace{\panelcolgap}%
\subfloat[Bursty workloads]{\includegraphics[width=\panelwidth]{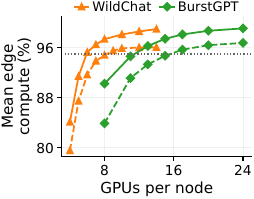}}
\caption{Mean edge-served compute versus GPU fleet size with observed-period demand. Solid: dynamic placement. Dashed: previous-day static placement. Dotted: 95\% target.}\label{fig:hardware}
\end{figure}

\noindent\textbf{\textit{GPU capacity savings.}}
With observed current-period demand, previous-day static requires 20.00--50.00\% more GPUs than dynamic placement at the smallest tested fleets achieving 95\% mean edge-served compute (Fig.~\ref{fig:hardware}). The dynamic/static fleet sizes are 6/8 GPUs per node on Synthetic, 5/6 on Azure, 6/9 on WildChat, and 13/17 on BurstGPT. Section~\ref{subsec:past_only} examines capacity under delayed observations, unsmoothed arrivals, and sequential loading.

\subsection{Factors Governing Placement Value}\label{subsec:eval_theory}

Fixed model-demand shares make GPU demands vary proportionally, yielding zero placement value in the pooled reference with divisible capacity and equal cloud values per GPU-second. For each Synthetic day, Fig.~\ref{fig:cdf}(b) interpolates between fixed and original shares using $u_m^t(\varsigma):=(1-\varsigma)\bar s_m U^t+\varsigma u_m^t$, where $\bar s_m$ is model $m$'s daily share of offered GPU work. Values $\varsigma=0,0.5,1$ preserve period-wise aggregate GPU demand and model-specific daily GPU work. We normalize capacity by each day's $G^{\mathrm{dyn}}$ and average the daily ratios of $\Gamma$ to full cloud offloading cost.

Under the original shares, placement value peaks at 14.67\% of full offloading cost at $0.70\,G^{\mathrm{dyn}}$. Dynamic placement directs scarce GPUs toward models experiencing higher demand. Placement value vanishes once a static placement accommodates all individual peaks (Theorem~\ref{thm:window}). Appendix~\ref{app:rerun_protocol} reports further sensitivity results.

\begin{figure}[t]
\centering
\subfloat[Realized savings]{\includegraphics[width=\panelwidth]{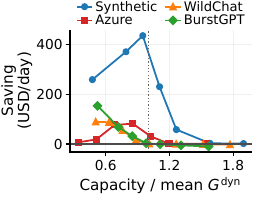}}%
\hspace{\panelcolgap}%
\subfloat[Integer-instance reference]{\includegraphics[width=\panelwidth]{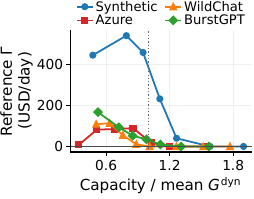}}
\caption{Median daily savings over hindsight static and pooled integer-instance placement value $\Gamma$. Fleet size is normalized by the trace-mean $G^{\mathrm{dyn}}$.}\label{fig:fleet}
\end{figure}

\noindent\textbf{\textit{GPU scarcity and loading overhead.}}
Larger fleets leave less cloud offloading to offset loading costs. Across 46 paired BurstGPT days with observed-period demand, the median daily saving over hindsight static falls from \$152.84 at eight GPUs per node to $-\$9.92$ at the largest plotted fleet of 24 GPUs per node (Fig.~\ref{fig:fleet}(a)).

For WildChat and BurstGPT, the median worst-case loading overhead of the frictionless schedule exceeds the median pooled placement value. This diagnostic starts from a warm allocation and upper-bounds loading-induced offloading costs; a nonpositive net value is therefore inconclusive (Corollary~\ref{cor:breakeven} and Remark~\ref{rem:negative_breakeven}). Appendix~\ref{app:rerun_protocol} reports both pooling configurations and execution results. In the observed-period BurstGPT sweep with 15-minute updates, increasing the loading fee from \$0.10 to \$1 per instance reduces mean daily loads from 106.98 to 102.50 and median daily savings over previous-day static from 26.50\% to $-11.07\%$ (Supplementary Fig.~\ref{fig:prices}). Thus, loading costs can outweigh potential offloading savings. Supplementary Table~\ref{tab:app_price} examines cloud offloading prices.

\noindent\textbf{\textit{Controlled demand-composition experiments.}}
We compare original demand with transformed demand maintaining each model's daily share throughout the day, preserving period-wise aggregate GPU demand and model-specific daily GPU work. Both traces inherit identical instance counts, holding timers, and battery charge from unmodified historical demand. For each trace, hindsight static and dynamic placement share realized demand and identical routing, loading, holding-time, and energy constraints, with static placement additionally fixing instance counts throughout the day. We evaluate twelve previously studied non-pilot BurstGPT days and ten ServeGen days at the smaller fleet sizes. The transformation changes both individual model-demand peak magnitudes and temporal share variation.

\begin{figure}[t]
\centering
\subfloat[BurstGPT, 8 GPUs/node]{\includegraphics[width=\panelwidth]{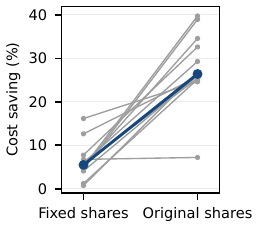}}%
\hspace{\panelcolgap}%
\subfloat[ServeGen, 6 GPUs/node]{\includegraphics[width=\panelwidth]{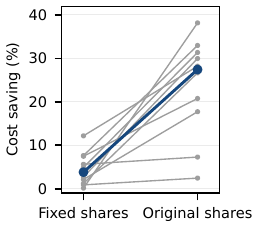}}
\caption{Paired daily savings over hindsight static under fixed and original demand shares from a common starting state. Gray lines connect results for the same day; blue lines connect medians.}\label{fig:fixed_start}
\end{figure}

In the feasible hindsight schedules, restoring the original shares increases median daily savings over static placement from 5.48\% to 26.42\% on BurstGPT and from 3.82\% to 27.44\% on ServeGen (Fig.~\ref{fig:fixed_start}). Solver bounds certify greater optimal dollar savings under original shares on 11 of 12 BurstGPT days and 9 of 10 ServeGen days (Supplementary Table~\ref{tab:fixed_start}). These results demonstrate the importance of temporal demand composition when period-wise aggregate GPU demand and model-specific daily GPU work remain unchanged.

On BurstGPT, restoring the original shares increases mean daily cloud offloading savings relative to hindsight static by \$61.06, while additional loading fees increase by only \$2.91, illustrating how temporal GPU reuse can economically justify additional instance loads.

\noindent\textbf{\textit{Geographical routing flexibility.}}
Wider routing reach allows smaller static fleets to access already loaded instances at other nodes, generally reducing placement value. With larger fleets, static placement already serves nearly all GPU work at the edge, so additional routing flexibility primarily redistributes workloads (Supplementary Table~\ref{tab:network_budget}). Spatial resource pooling can therefore diminish the value of temporal GPU reuse.

Realizing hindsight placement value requires identifying demand shifts sufficiently early to justify instance loading. In a separate sweep using transformed historical demand, the observed-period controller with persistence forecasts incurs higher median daily costs than hindsight static in all tested BurstGPT configurations (Appendix~\ref{app:rerun_protocol}). Thus, substantial hindsight placement value does not necessarily translate into achievable savings under limited demand information.

\subsection{Performance of Rolling-Horizon Placement}\label{subsec:eval_baselines}

\noindent\textbf{\textit{Observed-period comparisons.}}
Joint placement achieves lower operating costs than reactive autoscaling on every original test day. This comparison captures the combined effects of demand grouping, GPU allocation, instance packing, and loading decisions. Previous-day hourly planning performs comparably on Synthetic and Azure but incurs substantially higher costs on WildChat and BurstGPT, where demand bursts can shift across days (Table~\ref{tab:baselines}).

\noindent\textbf{\textit{Value of look-ahead.}}
New instances may recover loading costs through subsequent offloading savings. At the same update frequency, restricting optimization to the current period increases operating costs by a paired mean of 9.93\% on BurstGPT and 8.89\% on Synthetic (Supplementary Table~\ref{tab:factor}).

\noindent\textbf{\textit{Placement savings without battery storage.}}
With batteries disabled for both policies, reduced cloud offloading accounts for nearly all cost savings over previous-day static. Median paired daily savings remain 78.00\% on Synthetic and 24.52\% on BurstGPT across their original test days (Supplementary Section~\ref{subsec:eval_factor}).

\noindent\textbf{\textit{Block budgets with forecast updates.}}
With 10\% slack and exact block data, the safeguard retains the budget in all 384 windows across four diagnostic days. Under refreshed forecasts, increasing slack from zero to 10\% of the inherited-start plan's cost reduces budget removals from 181 to 80 windows (Supplementary Table~\ref{tab:safeguard}). The fallback continues to enforce physical constraints. Instance-dependent allowances can be large relative to operating costs, particularly under forecast updates, reflecting inherited-state restrictions and potentially loose free-start lower bounds.

\begin{table}[t]
\caption{Median paired cost premium $100(C_{\mathrm{policy}}-C_{\mathrm{dyn}})/C_{\mathrm{dyn}}$ (\%). Percentage savings elsewhere use the comparator cost as the denominator.}\label{tab:baselines}
\centering\footnotesize\setlength{\tabcolsep}{2.5pt}
\resizebox{\columnwidth}{!}{%
\begin{tabular}{@{}lrrrr@{}}
\toprule
\textbf{Policy} & \textbf{Synth.} & \textbf{Azure} & \textbf{WildChat} & \textbf{BurstGPT}\\
\midrule
Reactive autoscaling & $+170.71$ & $+40.71$ & $+60.92$ & $+81.86$\\
Re-plan every hour & $+12.24$ & $+1.08$ & $+68.41$ & $+86.40$\\
Prev.-day hourly & $+7.11$ & $+5.00$ & $+413.83$ & $+325.73$\\
Prev.-day static & $+395.45$ & $+17.34$ & $+64.21$ & $+36.05$\\
Hindsight static & $+395.45$ & $+17.34$ & $+8.10$ & $+2.30$\\
\bottomrule
\end{tabular}}
\end{table}

\subsection{Impact of Delayed Demand Observations}\label{subsec:past_only}

With reporting delay $d$, a placement decision at minute $s_t$ uses forecasts based only on arrivals before minute $s_t-d$. The period-level replay isolates delayed placement decisions by fixing placement, reoptimizing routing and energy dispatch using realized period demand, and accounting for minute-level overflow. We evaluate one- and five-minute delays on BurstGPT and WildChat and a one-period delay on BurstGPT, WildChat, and ServeGen (Appendix~\ref{app:operational_controls}). The sequential replay instead dispatches each minute's arrivals using the instances ready in that minute.

\noindent\textbf{\textit{Capacity retention.}}
Delayed observations can prompt premature instance removal. A per-node GPU allocation floor limits reductions in allocated capacity while allowing model shares to change. At a one-period delay in the period-level replay, the floor reverses the negative median daily savings over previous-day static in all four configurations (Supplementary Table~\ref{tab:past_only}). When allocated GPU-hours are priced, unconstrained placement costs less than placement with the floor on the tested BurstGPT and WildChat days.

\noindent\textbf{\textit{Matched retention and dispatch.}}
Joint planning and forecast-aware autoscaling share the previous-day static starting placement, whose GPU allocation establishes a per-node floor; either policy may retain additional instances. Both use persistence forecasts, repeating each model's latest reported 15-minute mean demand over the forecast window. Nodes transfer weights sequentially and initialize each engine after transfer. Both planners approximate loading losses at the period level and share the minute-level dispatcher, with fixed daily grid prices and batteries and local renewable generation disabled.

\noindent\textbf{\textit{Operating cost savings.}}
At a 15-minute reporting delay under nominal arrivals, joint planning achieves median paired daily savings over previous-day static of 12.14\% on BurstGPT with eight GPUs per node and 13.32\% on ServeGen with six GPUs per node. Relative to forecast-aware autoscaling, aggregate cost savings are 2.09\% and 1.08\%, respectively. On ServeGen, joint planning allocates more GPU time to 7B and less to 34B; additional 34B offloading costs and loading fees offset most of the 7B offloading savings, yielding a median paired daily saving of $-0.45\%$ (Supplementary Table~\ref{tab:hourly_delay_cost}).

On the larger fleets, autoscaling allocates more GPUs and loads fewer instances. Joint planning incurs aggregate costs 3.29\% higher on BurstGPT and 5.70\% higher on ServeGen, with additional cloud offloading outweighing grid savings on BurstGPT. Aggregate-cost comparisons give greater weight to days with higher comparator costs. At the 15-minute delay under nominal arrivals, paired-day 95\% bootstrap confidence intervals for median daily savings over autoscaling include zero on all four fleets, providing no conclusive evidence of a difference in median daily cost (Appendix~\ref{app:operational_controls}).

\begin{figure}[t]
\centering
\subfloat[BurstGPT, 8 GPUs/node]{\includegraphics[width=\panelwidth]{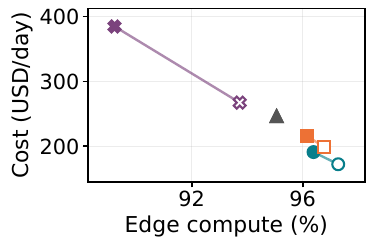}}%
\hspace{\panelcolgap}%
\subfloat[BurstGPT, 15 GPUs/node]{\includegraphics[width=\panelwidth]{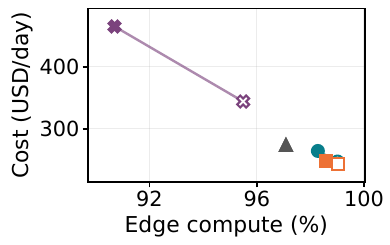}}\par\vspace{\panelrowgap}
\subfloat[ServeGen, 6 GPUs/node]{\includegraphics[width=\panelwidth]{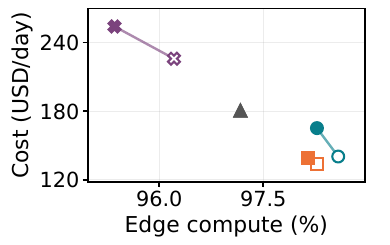}}%
\hspace{\panelcolgap}%
\subfloat[ServeGen, 9 GPUs/node]{\includegraphics[width=\panelwidth]{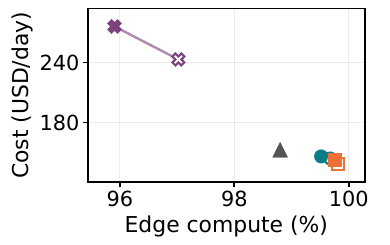}}
\caption{Median daily cost and mean daily edge-served compute with Poisson arrivals and sequential dispatch. Circles and squares show joint planning and forecast-aware autoscaling with the allocation floor. Triangles show previous-day static and crosses show joint planning without the floor. Open and filled markers denote 0- and 15-minute reporting delays.}\label{fig:matched_delay}
\end{figure}

On BurstGPT with eight GPUs per node, increasing the reporting delay from zero to 15 minutes reduces aggregate savings over autoscaling from 6.26\% to 2.09\%. Reduced 70B offloading savings account for nearly three quarters of the decline in cloud savings on each smaller fleet. Replacing nominal arrivals with scaled trace minute counts at the 15-minute delay makes joint planning 0.96\% more expensive on the smaller BurstGPT fleet, primarily because of additional cloud offloading. Thus, achievable savings depend on both demand information and arrival patterns (Fig.~\ref{fig:matched_delay} and Appendix~\ref{app:operational_controls}).

\noindent\textbf{\textit{GPU capacity requirements.}}
We vary fleet size across twelve BurstGPT days using unsmoothed, training-scaled minute counts, a one-period reporting delay, and common initial placement, sequential loading, and dispatch. The highest mean edge-served compute is 94.24\%, achieved by forecast-aware autoscaling and below the 95\% target (Supplementary Table~\ref{tab:delayed_hardware}). Thus, the hardware savings in Section~\ref{subsec:eval_cost} are not established under this protocol, which combines delayed observations, unsmoothed arrivals, and sequential loading and dispatch. Despite matching allocation floors, autoscaling retains more capacity, serves more GPU work locally, and incurs lower cloud offloading costs. At the largest tested fleet, it allocates 12.99 GPUs per node on average, compared with 11.78 for joint placement.

\noindent\textbf{\textit{Equal GPU occupancy.}}
To distinguish placement decisions from differences in allocated capacity, we compare both policies with exactly eight of twelve installed GPUs allocated per node. At standard loading speed and a \$0.10 loading fee, joint planning costs 4.31\% less than autoscaling during forecast-selected demand-shift periods in the reserved BurstGPT group, but 1.05\% more in the discovery group. Full-day comparisons and loading sensitivities are reported in Supplementary Table~\ref{tab:equal_occupancy_sensitivity}.

In a retrospectively selected BurstGPT case with fourfold loading speed and a \$1 loading fee, joint planning removes 70B capacity before its demand increases. Retaining the inherited placement for the same 45 minutes reduces cost from \$59.87 to \$29.09, serving more GPU work but fewer requests because more capacity remains allocated to 70B (Appendix~\ref{app:operational_controls}). This example illustrates that premature removal of model-specific capacity can increase cloud offloading even after newly deployed instances become ready; faster loading alone cannot compensate for inaccurate demand forecasts.

\subsection{Impact of Placement Update Intervals}\label{subsec:eval_intervals}
We vary placement update intervals from 15 minutes to four hours in a continuous replay of ten ServeGen days repeated over three cycles. Both policies share a 90-minute forecast window, an execution-period GPU allocation floor, and minute-level dispatch (Appendix~\ref{app:operational_controls}). The autoscaler sizes its target over the 45-minute hold time and repairs it over the full window. Each policy holds placement until its next update, including when the interval exceeds the forecast window. Forecast-aware autoscaling achieves lower operating cost and higher edge-served compute in all eight fleet--interval configurations, including in the first cycle. With nine GPUs per node and 15-minute updates, joint planning assigns fewer GPU-hours to 70B and 34B and incurs \$1,032.62 in additional cloud offloading costs (Supplementary Table~\ref{tab:cadence}).

\begin{figure}[t]
\centering
\subfloat[Six GPUs per node]{\includegraphics[width=\panelwidth]{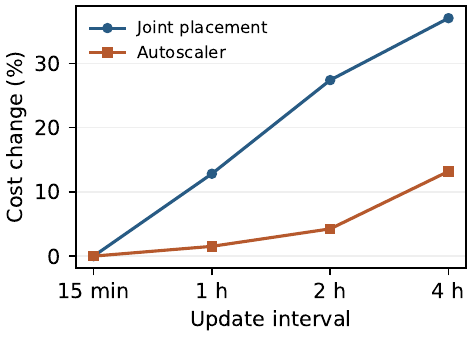}}%
\hspace{\panelcolgap}%
\subfloat[Nine GPUs per node]{\includegraphics[width=\panelwidth]{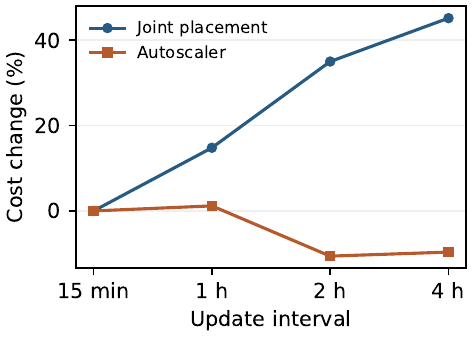}}
\caption{ServeGen cost changes relative to each policy's cost with 15-minute updates.}\label{fig:cadence}
\end{figure}

At six GPUs per node, extending joint planning's update interval from 15 minutes to four hours reduces loading fees by \$65.10 and adds \$2,004.93 in cloud costs over the replay. Retained instances can also serve recurring demand peaks. With nine GPUs per node, the two-hour autoscaler keeps its first-cycle mix through the last two cycles (Fig.~\ref{fig:cadence}).

\begin{samepage}
\section{Conclusion}\label{sec:conclusion}
Pooled capacity thresholds and a loading-cost condition explain when rotating model instances can reduce the GPU fleet and its operating bill. Restoring time-varying model shares in the paired BurstGPT and ServeGen replays increases the savings over hindsight static placement by creating opportunities to reuse scarce GPUs. Wider routing and larger fleets can cover peaks with already loaded instances, leaving fewer cloud charges to offset the cost of moving capacity. Current-period demand information supports hardware savings on the tested fleet grid. Under delayed reports, a new instance may miss the demand peak, and the displaced model may need its capacity again. In these conditions retaining capacity, as forecast-aware autoscaling does, can lower costs.
\par
\end{samepage}

\clearpage
\appendices
\renewcommand{\thesubsubsection}{\mbox{\thesubsection-\Alph{subsubsection}}}
\renewcommand{\thesubsubsectiondis}{\thesubsubsection.}

\section{Proofs}\label{app:proofs}
\begin{proof}[NP-hardness of~\eqref{eq:full}]
For a 0--1 knapsack decision instance with item weights $\chi_m\in\Z_{>0}$, positive integer values $\nu_m$, capacity $Q$, and target value $V$, use one period and one node with $Q$ unit-memory GPUs. Set $\underline\gamma^m=\chi_m$, so $n_m=\chi_m$. Set $S^m=1$, $\mathrm{BW}^{\mathrm{load}}=2|\calM|$, $t_m^{\mathrm{init}}=0$, and $\Delta=1$, giving $\ell=1/(2|\calM|)$. Start empty, with demand $1$\,req/s per model and $\theta_m=1/[\chi_m(1-\ell)]$. Set cloud prices to $\nu_m$ and all other costs to zero. Choose the latency budget to admit the node and the grid cap to cover maximum idle, serving, and cooling power. Set $\mathrm{BW}^{\mathrm{req}}=\sum_m(h^m+f^m)\tau$ so that~\eqref{eq:request_bandwidth} admits all demand. The one-period hold constraint allows an initial change. Any knapsack subset loads one instance per selected model within the load bandwidth limit, and each instance can serve all of its model's demand. Its cost is $\sum_m\nu_m$ minus the subset value. Conversely, the models with at least one instance in any feasible placement form a subset of weight at most $Q$, and unplaced models incur their full offload cost. Hence a feasible plan costs at most $\sum_m\nu_m-V$ if and only if a subset of value at least $V$ fits. The construction has polynomial rational encoding length~\cite{garey1979np}.
\end{proof}

\begin{proof}[Proof of Theorem~\ref{thm:window}]
Write $\phi_t(g):=\sum_mv_m(u_m^t-g_m)^+$ and $\bar v:=\max_mv_m$. The continuous costs attain their minima because $\phi_t$ is continuous and $\mathcal G(G)$ is compact and nonempty.

(i) For every $g\in\mathcal G(G)$, $\sum_t\phi_t(g)\ge\sum_t\min_{g'\in\mathcal G(G)}\phi_t(g')$. Minimizing the left-hand side over $g$ gives $C^{\mathrm{stat}}(G)\ge C^{\mathrm{dyn}}(G)$. For the upper bound, $g=0$ gives $C^{\mathrm{stat}}(G)\le\Delta\sum_t\sum_mv_mu_m^t$. For every $g\in\mathcal G(G)$,
\[
\textstyle\phi_t(g)\ge\sum_mv_mu_m^t-\sum_mv_mg_m\ge\sum_mv_mu_m^t-\bar vG,
\]
so $C^{\mathrm{dyn}}(G)\ge\Delta\sum_t\sum_mv_mu_m^t-|\calT|\Delta\bar vG$. Subtracting the two bounds gives $\Gamma(G)\le|\calT|\Delta\bar vG$.

(ii) Because $v_m>0$, $\phi_t(g)=0$ if and only if $g\ge u^t$ componentwise. Hence $C^{\mathrm{dyn}}(G)=0$ if and only if for every $t$ some $g\in\mathcal G(G)$ satisfies $g\ge u^t$, that is, $U^t\le G$ for every $t$, or $G\ge G^{\mathrm{dyn}}$. Likewise $C^{\mathrm{stat}}(G)=0$ if and only if a single $g\in\mathcal G(G)$ satisfies $g_m\ge\max_tu_m^t$ for all $m$, that is, $G\ge G^{\mathrm{stat}}$. On $G^{\mathrm{dyn}}\le G<G^{\mathrm{stat}}$ we therefore have $C^{\mathrm{dyn}}(G)=0<C^{\mathrm{stat}}(G)$. For the bounds on $\kappa$, $\max_t\sum_mu_m^t\le\sum_m\max_tu_m^t\le|\calM|\max_m\max_tu_m^t\le|\calM|\max_tU^t$.

(iii) With $v_m=\pi$, any feasible $g$ must leave at least $(U^t-G)^+$ uncovered. This bound is attained by allocating up to $u_m^t$ to each model until $\min(G,U^t)$ is assigned, so $C^{\mathrm{dyn}}(G)=\pi\Delta\sum_t(U^t-G)^+$. Let $\sigma$ order periods so that every $u_m$ is nondecreasing. Then $U$ is nondecreasing and all models peak in the last period, so $G^{\mathrm{stat}}=G^{\mathrm{dyn}}$. For $G\ge G^{\mathrm{dyn}}$, part (ii) gives zero cost for both placements. Otherwise, prepend a zero-demand dummy period and take the last rank $\rho$ for which $U^{\sigma(\rho)}\le G$. The next rank has $U^{\sigma(\rho+1)}>G$, even when some earlier totals tie. Set $\vartheta:=(G-U^{\sigma(\rho)})/(U^{\sigma(\rho+1)}-U^{\sigma(\rho)})\in[0,1)$ and $g_m:=(1-\vartheta)u_m^{\sigma(\rho)}+\vartheta u_m^{\sigma(\rho+1)}$. Then $g\ge0$, $\sum_mg_m=G$, and $g$ dominates each need vector through rank $\rho$ and is dominated by each later vector. Thus $\phi_t(g)=\pi(U^t-G)^+$ in every period, so this single allocation attains the dynamic cost.
\end{proof}

\begin{proof}[Proof of Theorem~\ref{thm:window} for whole instances]
Write $\psi_t(r):=\phi_t(n\circ r)=\sum_mv_m(u_m^t-n_mr_m)^+$, where $n\circ r$ has entries $n_mr_m$.

(i) The argument for (i) uses only that the feasible set is the same in every period and contains $0$. Both hold for $\mathcal R(G)$, and every $r\in\mathcal R(G)$ satisfies $\sum_mv_mn_mr_m\le\bar vG$. Hence $0\le\Gamma(G)\le|\calT|\Delta\bar vG$.

(ii) Because $v_m>0$, $\psi_t(r)=0$ if and only if $n_mr_m\ge u_m^t$ for all $m$. Since $r_m$ is an integer and $u_m^t/n_m=\Lambda_m^t/(n_m\theta_m)$, this is equivalent to $r\ge w^t$ componentwise. If $r\ge w^t$, then $\sum_mn_mr_m\ge\sum_mn_mw_m^t$, and $r=w^t$ attains equality. Hence some $r\in\mathcal R(G)$ has $\psi_t(r)=0$ if and only if $\sum_mn_mw_m^t\le G$, and $C^{\mathrm{dyn}}_{\mathrm{int}}(G)=0$ if and only if $G\ge G^{\mathrm{dyn}}_{\mathrm{int}}$. Likewise, one $r\in\mathcal R(G)$ has $\psi_t(r)=0$ in every period if and only if $r_m\ge\max_tw_m^t$ for all $m$, so $C^{\mathrm{stat}}_{\mathrm{int}}(G)=0$ if and only if $G\ge G^{\mathrm{stat}}_{\mathrm{int}}$. Both costs are nonnegative, so $\Gamma(G)>0$ on $[G^{\mathrm{dyn}}_{\mathrm{int}},G^{\mathrm{stat}}_{\mathrm{int}})$ and $\Gamma(G)=0$ for $G\ge G^{\mathrm{stat}}_{\mathrm{int}}$. The ratio bound follows as before: $\max_t\sum_mn_mw_m^t\le\sum_mn_m\max_tw_m^t\le|\calM|\max_t\sum_mn_mw_m^t$. Finally, $u_m^t\le n_mw_m^t<u_m^t+n_m$ gives $G^{\mathrm{dyn}}\le G^{\mathrm{dyn}}_{\mathrm{int}}<G^{\mathrm{dyn}}+\sum_mn_m$ and $G^{\mathrm{stat}}\le G^{\mathrm{stat}}_{\mathrm{int}}<G^{\mathrm{stat}}+\sum_mn_m$.

Part (iii) does not generally extend to whole instances.
Consider $\Delta=1$, $v_m=1$, $G=2$, and two models
with $n_1=2$, $n_2=1$, and comonotone demand sequences
$(u_1^0,u_1^1)=(1,1)$ and $(u_2^0,u_2^1)=(0,2)$. With divisible capacity, the value is zero: $U=(1,3)$, so $C^{\mathrm{dyn}}(2)=1$, and the static $g=(1,1)$ also costs $1$. With whole instances, $\mathcal R(2)=\{(0,0),(0,1),(0,2),(1,0)\}$. Dynamic placement uses $r=(1,0)$, then $r=(0,2)$, for cost $0+1=1$. The best static allocations, $(1,0)$ and $(0,2)$, each cost $2$, so $\Gamma(2)=1$.
\end{proof}

\begin{proof}[Proof of Corollary~\ref{cor:friction}]
In the pooled reference, a schedule $r$ loads $(r_m^t-r_m^{t-1})^+$ instances of $m$ in period $t$. Setting $a_m^t:=n_m(r_m^t-r_m^{t-1})^+$ satisfies~\eqref{eq:load}, so~\eqref{eq:thr} allows serving rate $n_m\theta_m[r_m^t-\ell_m(r_m^t-r_m^{t-1})^+]$. Because $w_m^t\ge\Lambda_m^t/(n_m\theta_m)$, model $m$ is fully served in period $t$ if
\begin{align}\label{eq:serve_w}
r_m^t-\ell_m(r_m^t-r_m^{t-1})^+\ge w_m^t.
\end{align}
If $r_m^t\le r_m^{t-1}$, \eqref{eq:serve_w} reduces to $r_m^t\ge w_m^t$. If $r_m^t>r_m^{t-1}$, it reads $(1-\ell_m)r_m^t+\ell_mr_m^{t-1}\ge w_m^t$. In both constructions below, $r_m^t\ge w_m^t$ for $t\ge0$, and $r_m^{-1}\ge w_m^0=w_m^{-1}$ by assumption.

For~\eqref{eq:preload_threshold}, take $r_m^t:=\max\{w_m^t,w_m^{t+1}\}$ for $t=0,\ldots,T$. Then $r_m^{t-1}\ge w_m^t$ for every $t\ge0$: for $t\ge1$ by construction, for $t=0$ by assumption. If $r_m^t>r_m^{t-1}$, then $\ell_m\le1$ gives $(1-\ell_m)r_m^t+\ell_mr_m^{t-1}\ge r_m^{t-1}\ge w_m^t$.

For~\eqref{eq:immediate_threshold}, take $r_m^t:=\lceil w_m^t+\ell_m(w_m^t-w_m^{t-1})^+/(1-\ell_m)\rceil$. If $r_m^t>r_m^{t-1}$, the condition is equivalent to $r_m^t\ge w_m^t+\ell_m(w_m^t-r_m^{t-1})/(1-\ell_m)$, using $\ell_m<1$. Because $r_m^{t-1}\ge w_m^{t-1}$, the right-hand side is at most $w_m^t+\ell_m(w_m^t-w_m^{t-1})^+/(1-\ell_m)\le r_m^t$.

Both schedules are integral and satisfy $\sum_mn_mr_m^t\le G$ for every $t$ whenever $G$ is at least the stated maximum. The conclusion also holds for any load fraction not exceeding $\ell_m$. Condition~\eqref{eq:preload_threshold} needs only $\ell_m\le1$.
\end{proof}

\begin{remark}[Hold time]
Corollary~\ref{cor:friction} extends to~\eqref{eq:hold} when no hold is inherited. Split $0,\ldots,T$ into consecutive segments $\mathcal H_0,\mathcal H_1,\ldots$ of $T^{\mathrm{hold}}$ periods (the last may be shorter), let $\bar w_m^h:=\max_{t\in\mathcal H_h}w_m^t$, $\bar w_m^{-1}:=\bar w_m^0$, and keep $r_m$ constant within each segment. Each model then changes at most once in any $T^{\mathrm{hold}}$ consecutive periods, and only the first period of a segment can lose capacity to loading. The proof above, applied to segments, gives full service if $r_m^{-1}\ge\bar w_m^0$ and $G\ge\max_h\sum_mn_m\max\{\bar w_m^h,\bar w_m^{h+1}\}$ (with $\bar w_m^{h+1}:=\bar w_m^h$ for the last segment), or $G\ge\max_h\sum_mn_m\lceil\bar w_m^h+\ell_m(\bar w_m^h-\bar w_m^{h-1})^+/(1-\ell_m)\rceil$. At each segment start, same-segment loading uses this segment's peak (up to $T^{\mathrm{hold}}-1$ periods ahead), and preloading also uses the next segment's peak (up to $2T^{\mathrm{hold}}-1$ periods ahead). The second condition requires $\ell_m<1$ for all $m$.
Load bandwidth~\eqref{eq:load_bandwidth} is still not enforced.
\end{remark}

\begin{proof}[Proof of Corollary~\ref{cor:breakeven}]
Let $\delta_m^t:=(r_m^t-r_m^{t-1})^+$ and execute $r$ from $r^{-1}$ with $a_m^t=n_m\delta_m^t$, which satisfies~\eqref{eq:load}. The fee in~\eqref{eq:cost} is $c^{\mathrm{load}}\delta_m^t$. The throughput in~\eqref{eq:thr} is $n_m\theta_m(r_m^t-\ell_m\delta_m^t)\ge0$ since $\delta_m^t\le r_m^t$ and $\ell_m\le1$. Serving up to this rate, $(x+y)^+\le x^++y$ for $y\ge0$ bounds the offloaded rate by
\[
(\Lambda_m^t-n_m\theta_mr_m^t)^++n_m\theta_m\ell_m\delta_m^t .
\]
Multiplying by $c_m^{\mathrm{off}}\Delta\ge0$ and using $v_m=c_m^{\mathrm{off}}\theta_m$ bounds the period offload cost by $v_m\Delta(u_m^t-n_mr_m^t)^++v_mn_m\ell_m\Delta\,\delta_m^t$. Summing over $m$ and $t$, and adding the fees, the executed cost of $r$ is at most $C_r+\sum_mN_m(c^{\mathrm{load}}+v_mn_m\ell_m\Delta)$.

Now let $\bar r\in\mathcal R(G)$ be static and start from any feasible initial allocation. Loading in the first period can only reduce serving capacity below $n_m\theta_m\bar r_m$, and fees are nonnegative. Its cost is therefore at least $\Delta\sum_t\psi_t(\bar r)\ge C^{\mathrm{stat}}_{\mathrm{int}}(G)$. If~\eqref{eq:breakeven} holds, then
\[
\textstyle C_r+\sum_mN_m(c^{\mathrm{load}}+v_mn_m\ell_m\Delta)<C^{\mathrm{stat}}_{\mathrm{int}}(G),
\]
which proves the claim. The conclusion also holds for any load fraction not exceeding $\ell_m$. With $c_k^{\mathrm{rec}}>0$, the right-hand side of~\eqref{eq:breakeven} would also include $\sum_{m,t}c_k^{\mathrm{rec}}n_m|r_m^t-r_m^{t-1}|$, with $k$ the pooled GPU type.
\end{proof}

\begin{remark}[Nonpositive net value]\label{rem:negative_breakeven}
Let $\mathrm{NV}(r)$ be the left-hand side of~\eqref{eq:breakeven} minus its right-hand side. The test is inconclusive when $\mathrm{NV}(r)\le0$ because it charges a worst-case loading loss. If $r^{-1}=r^0$, as in Section~\ref{subsec:eval_theory}, a best static allocation held over the horizon has $N_m=0$ and $\mathrm{NV}=0$. The maximum over such warm-started schedules is therefore nonnegative. If $G\ge G^{\mathrm{stat}}_{\mathrm{int}}$, then $C^{\mathrm{stat}}_{\mathrm{int}}(G)=0$, so $\mathrm{NV}(r)\le0$ for every $r$. It is strictly negative if $C_r>0$ or some loaded model has $c^{\mathrm{load}}+v_mn_m\ell_m\Delta>0$. At this capacity the best static placement already incurs zero offload and loading cost in the reference when started warm.
\end{remark}

\begin{proof}[Proof of Lemma~\ref{lem:steer}]
Restrict an optimal feasible full-horizon offline solution to block $B$. Its initial battery charge and GPU allocation satisfy the free-start bounds. Relaxing the inherited holding times preserves feasibility of the restricted trajectory. The relaxation optimum, and hence its certified solver lower bound $L_B$, is at most the offline cost on the block. Summing over disjoint blocks gives $\sum_BL_B\le z^\star_{0,T}$. The relaxation also contains the feasible inherited-start plan, so $L_B\le U_B$ and $\alpha_B\ge0$.
\end{proof}

\begin{proof}[Proof of Theorem~\ref{thm:additive}]
Every window started in $B$ covers the remaining block because $|B|\le W$. Initially $F_B=0$, and the feasible inherited-start plan satisfies the budget as $\delta_B\ge0$. To extend past the block, set $a=\omega=x=0$, $q=1$, keep the placements and battery unchanged, and supply idle and cooling power from the grid under Assumption~\ref{asm:rh}. Suppose a feasible guarded window plan is returned and its first period is executed. If the block continues, the next window inherits the plan's battery, placements, and hold times. Its remaining in-block data are identical, so the previous plan's in-block tail is feasible. The committed cost increases by the cost of the executed period, and the tail's cost falls by the same amount. The tail therefore satisfies the same budget, and Assumption~\ref{asm:rh} extends it beyond $B$ as needed. By induction, if each guarded solve returns a feasible plan, the last budget constraint yields $C_B\le U_B+\delta_B$. Using Lemma~\ref{lem:steer} gives
\[
\textstyle\sum_BC_B\le\sum_B(L_B+\alpha_B+\delta_B)
\le z^\star_{0,T}+\sum_B(\alpha_B+\delta_B).
\]
The induction establishes feasibility along guarded commitments. The execution bound requires feasible solutions under the budget and uses certified lower bounds, so exact optimization of either block MILP is unnecessary.
\end{proof}

\begin{proof}[Proof of Proposition~\ref{prop:forecast}]
By definition of the nonnegative excess, $C_B\le\beta_B+R_B=\hat L_B+\hat\alpha_B+\delta_B+R_B$. Also $\hat L_B\le L_B+(\hat L_B-L_B)^+$. Therefore
\[
\textstyle C_B\le L_B+\hat\alpha_B+\delta_B+(\hat L_B-L_B)^++R_B.
\]
Subtract $L_B$ and sum to bound the certified gap $\sum_B(C_B-L_B)$. Lemma~\ref{lem:steer} then gives~\eqref{eq:forecast}. The certificate uses realized costs and lower bounds together with the forecast bounds recorded at block start.
\end{proof}

\section{Chutes Replay and Load-Level Protocol}\label{app:chutes_complete}
The Chutes replay uses relative days 338--344 to fit a common scale, select models, and set load cutoffs. All 21 days from 345 through 365 use six GPUs per node, current-bin observations, and the previous-day profile forecast. Aliases are merged by weight identity. Qwen3-32B uses the 34B calibration profile, while Qwen2.5-72B-Instruct and DeepSeek-R1-Distill-Llama-70B use the 70B profile. Common scaling preserves model shares and daily demand variation. Geographic and energy inputs are simulated, timestamps are relative, and hindsight-static planning gaps are below 0.1\%.

The selected models cover 41.7\% of test chat/completion traffic, and Qwen3-32B supplies 99.5\% of their requests. Hindsight static serves 98.81\% of GPU work at the edge. Dynamic placement saves a mean of 1.38\% over hindsight static across paired days. Training terciles at 0.535 and 0.646 split the ratio of pooled GPU demand to fleet size. Table~\ref{tab:chutes_strata} sums costs within those levels from full-day schedules. At high load, extra loading outweighs the offload savings.

\begin{table}[!htbp]
\caption{Chutes savings versus hindsight static, summed by load level. Other includes energy, carbon, and battery.}\label{tab:chutes_strata}
\centering\footnotesize\setlength{\tabcolsep}{4pt}
\begin{tabular}{@{}lrrrrrr@{}}
\toprule
\textbf{Load} & \textbf{Intervals} & \shortstack{\textbf{Days}\\\textbf{positive}} & \shortstack{\textbf{Saving}\\\textbf{(\%)}} & \shortstack{\textbf{Cloud}\\\textbf{(\$)}} & \shortstack{\textbf{Loading}\\\textbf{(\$)}} & \shortstack{\textbf{Other}\\\textbf{(\$)}}\\
\midrule
Low & 96 & 9/10 & $+8.18$ & $+4.85$ & $-0.90$ & $+2.09$\\
Middle & 514 & 19/20 & $+14.86$ & $+67.02$ & $-16.10$ & $+2.98$\\
High & 1406 & 9/21 & $-0.41$ & $+69.03$ & $-76.60$ & $+0.18$\\
\bottomrule
\end{tabular}
\end{table}

\section{Evaluation Protocol and Reproducibility}\label{app:rerun_protocol}

\noindent\textbf{\textit{Trace construction.}} Synthetic demand shifts from 34B during working hours to 70B in the evening, using 15 fixed seeded day pairs. Azure uses the May 2024 inference trace~\cite{stojkovic2025dynamollm}. Conversation drives the 70B and 7B slots, and code drives 34B. The WildChat-4.8M release\footnote{\url{https://huggingface.co/datasets/allenai/WildChat-4.8M}.} of WildChat~\cite{zhao2024wildchat} maps gpt-4o, o1-mini, and gpt-4o-mini request timestamps to the 70B, 34B, and 7B slots, respectively. It uses November 2--17, 2024, excluding November 3 and 4 during preprocessing. The BurstGPT-1 release maps ChatGPT conversation, ChatGPT API, and GPT-4 traffic to the same three slots, respectively~\cite{burstgpt2024}. Recorded tests include every retained day with a consecutive preceding day for planning and forecasts.

WildChat and BurstGPT use complete days with at least 300 requests per model slot. For each slot, the rate in 15-minute bin $t$ averages raw bins $t-2,\dots,t+1$, spanning 30 minutes before and after the bin's start. Zero-padding the recorded series lowers the final bin on the last test day in both traces. Azure uses aligned 15-minute conversation and code profiles without smoothing. For all three recorded traces, each day and model is divided by its own daily mean and scaled to the Synthetic nominal mean. This removes day-to-day variation in per-model volume, so previous-day plans and forecasts face only within-day shape errors.

\begin{table}[t]
\caption{Pooled divisible-GPU capacity thresholds. The thresholds are across-day means. The table gives the mean daily ratio $\kappa$ and its range in parentheses.}\label{tab:instances}
\centering\footnotesize\setlength{\tabcolsep}{3pt}
\begin{tabular}{@{}lrrrrl@{}}
\toprule
\textbf{Trace} & \textbf{Days} & \textbf{Fleet} & $G^{\mathrm{dyn}}$ & $G^{\mathrm{stat}}$ & $\kappa$\\
\midrule
Synthetic & 15 & 24 & 25.30 & 33.97 & 1.34 (1.33--1.36)\\
Azure & 3 & 16 & 23.42 & 25.80 & 1.10 (1.07--1.16)\\
WildChat & 12 & 28 & 31.66 & 37.83 & 1.20 (1.02--1.62)\\
BurstGPT & 46 & 60 & 61.17 & 73.49 & 1.22 (1.02--1.67)\\
\midrule
ServeGen & 11 & 24 & 24.20 & 26.18 & 1.09 (1.02--1.20)\\
\bottomrule
\end{tabular}
\end{table}

\begin{table*}[!t]
\caption{Demand information and update timing by policy. O denotes the observed-period replay. D denotes the delayed-report replay with period-level redispatch.}\label{tab:policy_spec}
\centering\footnotesize
\setlength{\tabcolsep}{4pt}
\renewcommand{\arraystretch}{1.07}
\begin{tabular}{@{}L{0.18\textwidth}L{0.21\textwidth}L{0.11\textwidth}L{0.45\textwidth}@{}}
\toprule
\textbf{Policy} & \textbf{Demand for placement} & \textbf{Updates} & \textbf{Placement rule}\\
\midrule
Previous-day static (O, D) & Previous-day bins & Fixed all day & Optimize one full-day composition.\\
Hindsight static (O, D) & Realized test day & At $t=0$ & Optimize one full-day composition and pay the initial loads.\\
\midrule
Reactive autoscaling (O) & Current processed bin & 15\,min & Size instances from demand within each strict reach group. Keep idle instances for one period.\\
Forecast-aware autoscaling (D) & Peak forecast over the hold time & 15\,min & Add instances if forecast cloud savings cover the load fee and lost service. Keep idle instances while GPUs are free.\\
\midrule
Block re-planning (O) & Current bin and forecast & 1--24\,h & Plan using the block length as the horizon and hold its composition fixed.\\
Historical hourly (O) & Previous day or mean of up to seven preceding days & 1\,h & Solve hourly blocks from the inherited state. Hold the mix within each hour.\\
$W=1$ (O) & Current processed bin & 15\,min & Optimize one period. A load must pay back within that period.\\
Dynamic (O, D) & Current processed bin (O) or latest report (D), with forecasts & 15\,min & Solve the $W=6$ placement, routing, and energy problem and commit the first period.\\
Capacity floor (D) & As dynamic & 15\,min & At each node and window period, match or exceed the previous-day static allocation, counting GPUs that are loading.\\
Hedged dynamic (D) & Forecast with per-model headroom & 15\,min & Scale the forecast by the training-day 80th percentile of realized-to-forecast demand, clipped to $[1,3]$. The oracle uses a factor of one.\\
\bottomrule
\end{tabular}
\par\smallskip
\begin{minipage}{\textwidth}\footnotesize
\textit{Shared conditions.} Within each replay, policies share the starting instances and battery state, hold time, load fee, loss, and bandwidth. Headroom applies only to hedged dynamic. Static plans use realized energy in O and the initial forecast in D. The previous-day plan in D uses bins up to 60\,min before midnight and carries the last reported bin through the final hour.

\smallskip
\textit{Autoscaling.} Both rules grant GPUs by avoided cloud cost per GPU, pack instances on the node with the most free GPUs in the reach group, and repair targets under common constraints. The reactive rule targets $\lceil\text{demand}/(n_m\theta_m)\rceil$ instances. The forecast-aware rule uses its forecast to break repair ties. The strict cutoff $D_{i,j}^{m_0}\le\bar L$ uses reference model $m_0$ (70B in the original cohort and 34B in Chutes). A 1\,$\mu$s tolerance joins all four nodes in the forecast-aware comparisons.

\smallskip
\textit{Dispatch.} In O, the common $W=6$ dispatch window fixes all static offsets, the current block for block and historical plans, and only the current offset for reactive autoscaling. Dynamic and $W=1$ use their own MILP solutions. In D, routing and energy are re-solved on realized period demand with placements fixed, then a minute-level flow sends overflow to the cloud.
\end{minipage}
\end{table*}
The original cohort uses 15 Synthetic, 3 Azure, 12 WildChat, and 46 BurstGPT test days with the H100 calibration in Table~\ref{tab:calibration}. Each day contains 96 periods of 15\,min. Table~\ref{tab:simparams} lists the remaining parameters. We derive integer-second startup inputs by subtracting the modeled transfer time at 1\,GB/s from the measured isolated restart time and rounding to the nearest second. For the 34B slot, vLLM quantizes a bfloat16 (BF16) checkpoint on load. The replay assumes a 34\,GB packed 8-bit floating-point (FP8) checkpoint and uses a 108\,s initialization term. Here $\ell_m=(t_m^{\mathrm{init}}+S^m/\mathrm{BW}^{\mathrm{load}})/\Delta$, which approximates lost capacity when multiple loads share the node's bandwidth.

\begin{figure}[t]
\centering
\subfloat[Synthetic]{\includegraphics[width=\panelwidth]{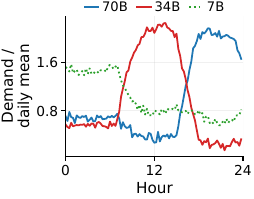}}%
\hspace{\panelcolgap}%
\subfloat[Azure]{\includegraphics[width=\panelwidth]{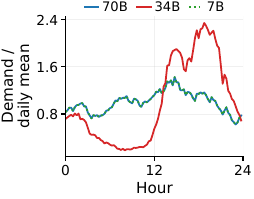}}\par\vspace{\panelrowgap}
\subfloat[WildChat]{\includegraphics[width=\panelwidth]{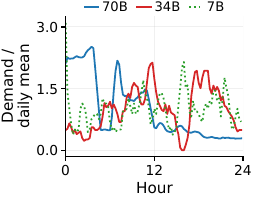}}%
\hspace{\panelcolgap}%
\subfloat[BurstGPT]{\includegraphics[width=\panelwidth]{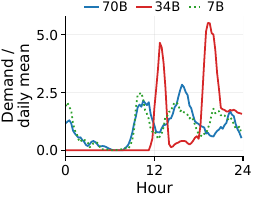}}
\caption{Per-model demand divided by its daily mean on one day per trace.}\label{fig:shapes}
\end{figure}

Fig.~\ref{fig:shapes} shows one test day of each trace. Synthetic rotates the model mix smoothly; Azure shifts the 34B peak against the coinciding 70B and 7B curves; WildChat and BurstGPT add bursts of individual models.

\begin{table}[!htbp]
\caption{Simulation parameters. Cooling, grid capacity, and battery power are listed per installed GPU.}\label{tab:simparams}
\centering\footnotesize\setlength{\tabcolsep}{3pt}
\begin{tabular}{@{}ll@{}}
\toprule
\textbf{Parameter} & \textbf{Value}\\
\midrule
Weights $S^m$ (70B/34B/7B) & 140/34/14\,GB\\
Startup $t_m^{\mathrm{init}}$ (70B/34B/7B) & 173/108/99\,s\\
Serving energy $\varepsilon^m$ (70B/34B/7B) & 0.05/0.035/0.01\,kW\,s/request\\
Load bandwidth $\mathrm{BW}^{\mathrm{load}}$ & 1\,GB/s\\
Cooling $P_j^{\mathrm{cool}}$; grid cap $\bar P_j^{\mathrm g}$ & 1.6--2.2\,kW; 15.6--21.9\,kW\\
Battery power $\bar P_j^{\mathrm c}=\bar P_j^{\mathrm d}$; $\eta^{\mathrm c}=\eta^{\mathrm d}$ & 2.5--3.75\,kW; 0.95\\
Battery degradation $B^{\mathrm{deg}}$ & \$0.012/kWh\\
Propagation delay $D^{\mathrm{prop}}_{i,j}$ & 5--35\,ms\\
Link bandwidth $\mathrm{BW}^{\mathrm{link}}$; $\tau$ & 10\,GB/s; 4 bytes/token\\
Request bandwidth $\mathrm{BW}_j^{\mathrm{req}}$ & 10\,GB/s per node\\
\bottomrule
\end{tabular}
\end{table}

\begin{table}[!htbp]
\caption{Median saving (\%) over the previous-day static plan by cloud price model.}\label{tab:app_price}
\centering\footnotesize\setlength{\tabcolsep}{3pt}
\begin{tabular}{@{}lrrrr@{}}
\toprule
\textbf{Cloud price} & \textbf{Synth.} & \textbf{Azure} & \textbf{WildChat} & \textbf{BurstGPT}\\
\midrule
RunPod $\times$0.25 & 59.88 & 11.15 & 12.63 & 11.14\\
RunPod $\times$0.5 & 72.01 & 13.34 & 22.87 & 18.14\\
RunPod $\times$1 (headline) & 79.82 & 14.78 & 39.03 & 26.50\\
RunPod $\times$2 & 84.47 & 15.67 & 53.95 & 35.62\\
RunPod $\times$4 & 87.01 & 16.11 & 61.35 & 38.61\\
Per-token API prices & 59.63 & 50.71 & 23.27 & 25.47\\
\bottomrule
\end{tabular}
\end{table}

\begin{figure}[t]
\centering
\includegraphics[width=0.7\columnwidth]{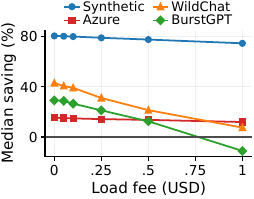}
\caption{Median saving over previous-day static by load fee.}\label{fig:prices}
\end{figure}

\noindent\textbf{\textit{Price sensitivity.}} At a fixed 15-minute update interval, Table~\ref{tab:app_price} varies the cloud tariff, and Fig.~\ref{fig:prices} varies the load fee. BurstGPT's median saving over previous-day static turns negative at \$1 per load.

\begin{table}[!htbp]
\caption{Safeguard diagnostics on four fixed days. Allowance percentages use each variant's daily cost.}\label{tab:safeguard}
\centering\footnotesize\setlength{\tabcolsep}{2.5pt}
\resizebox{\columnwidth}{!}{%
\begin{tabular}{@{}lrrrr@{}}
\toprule
& \textbf{Synth.} & \textbf{Azure} & \textbf{WildChat} & \textbf{BurstGPT}\\
\midrule
Forecast cost vs. unguarded (\%) & $+0.09$ & $0.00$ & $+1.05$ & $+0.40$\\
Relaxed / 96 windows & 19 & 23 & 13 & 25\\
Relaxed, exact data & 0 & 0 & 0 & 0\\
Exact-data allowance (\$) & 56.46 & 77.25 & 69.98 & 185.36\\
Forecast allowance (\$) & 66.29 & 112.51 & 335.06 & 671.35\\
\quad budget excess $\sum_BR_B$ (\$) & 2.64 & 18.14 & 10.02 & 551.79\\
Exact allowance / exact cost (\%) & 55.81 & 17.45 & 56.98 & 28.52\\
Forecast allowance / forecast cost (\%) & 63.87 & 25.41 & 251.83 & 98.71\\
Unguarded runtime (s/day) & 14.26 & 24.58 & 10.96 & 5.05\\
Safeguarded runtime (s/day) & 23.14 & 47.30 & 17.02 & 7.36\\
\bottomrule
\end{tabular}}
\end{table}

Historical hourly plans inherit the execution state and re-plan from the preceding day's demand. All in-hour offsets keep the selected placement.

The original experiment archive contains 11,244 accepted policy-day trajectories across the core evaluation and sensitivity studies. Independent validation reconstructs costs, physical loads, and request and compute service levels, and checks routing, loading, hold, power, and battery constraints over all 1,079,424 intervals. The maximum normalized residual is below $1.6\times10^{-7}$, within the fixed $2\times10^{-6}$ tolerance. Separate ServeGen, Chutes, and safeguard studies retain their own cohorts and protocols; they are not pooled into the original 76-day headline. The reported comparisons retain all tested days, capacity points, and negative outcomes.

The reactive comparisons separately evaluate the same zero-margin rule on all 108 test days across the six workload sources, with common demand inputs and initial states within each policy comparison. These replays are independently validated and are excluded from the original 11,244-trajectory count. The target groups guide instance selection; they are not hard partitions of the execution router's mean-delay feasible set.

\noindent\textbf{\textit{Pooled placement diagnostics.}} The reference tariff of \$9.58 per H100-hour gives equal cloud values per GPU-time across models. On the sensitivity grid underlying Fig.~\ref{fig:cdf}(b), the Synthetic reference stays below 0.50\% at every tested capacity for $\varsigma\le0.25$. With original shares it peaks at 14.67\% (\$520.00 per day) at $0.70\,G^{\mathrm{dyn}}$. The mean daily static-to-dynamic threshold ratio is 1.34. On the same grid, the corresponding peaks on Azure, WildChat, BurstGPT, and ServeGen range from 3.03\% to 6.61\%.

At six GPUs per node on Synthetic, the median realized saving over hindsight static is \$434.34 per day and the pooled integer-instance value is \$457.01. At 8, 13, 15, and 20 GPUs per node on BurstGPT, the corresponding realized savings are \$152.84, \$31.26, \$3.12, and $-\$5.51$ per day, with pooled reference values of \$166.68, \$52.46, \$34.25, and \$0.00. At eight GPUs per node, dynamic placement serves a mean 90.25\% of GPU work at the edge. At the 24-GPU endpoint, the median paired saving is $-\$9.92$ per day ($-4.17\%$) over hindsight static and \$33.23 per day (12.76\%) over previous-day static, across the same 46 days.

For the loading test in Corollary~\ref{cor:breakeven}, we pool the four nodes as in the reach-group graph with a 1\,$\mu$s tolerance. Starting warm, we charge the frictionless integer schedule for positive instance additions and worst-case cloud costs from lost service. The median net values are \$415, \$62, $-\$28$, and $-\$69$ per day on Synthetic, Azure, WildChat, and BurstGPT. The condition holds on 15 of 15, 3 of 3, 5 of 12, and 12 of 46 days, respectively. For WildChat and BurstGPT, the median offload values (\$11 and \$34) are below the median loading charges (\$42 and \$100). Treating the strict reach groups separately gives median net values of \$337, \$46, \$23, and $-\$42$.

The executed controller beats hindsight static on 10 of 12 WildChat and 27 of 46 BurstGPT days. On 3 WildChat and 18 BurstGPT days, the pooled fleet reaches the integer static threshold and $\Gamma=0$. The executed controller wins on only 1 and 2 of those days, respectively. The pooled diagnostic omits geography, hold constraints, and loading feasibility. The previous-day static comparison additionally includes mismatch between planning and actual demand.

\subsection{Routing Reach and GPU Capacity}\label{app:network_budget}
We take alternate dates from the fixed-start cohorts, starting with the first date. The relative day identifiers are 13, 20, 27, 35, 45, and 55 for BurstGPT and 004, 006, 008, 010, and 012 for ServeGen. Both policies see the same realized 15-minute rates. Each date and fleet starts from a placement planned from the preceding day's reported demand at 20\,ms and reused across budgets. The grid-only replay disables batteries and on-site generation and fixes each site's electricity tariff and carbon intensity at their first-period values. Cooling and site grid limits use the larger fleet's settings at both capacities.

West, Central, and East receive shares $(1,0.8,1.2)/3$ of every model's demand in every period. In that row order, the propagation delays to Arizona, Texas, Oregon, and Virginia are $\begin{psmallmatrix}5&20&15&35\\20&8&25&15\\35&18&30&5\end{psmallmatrix}$\,ms. The network-delay budget also includes model-dependent serialization. We assign Arizona and Oregon to West when measuring cross-region work. Instance loads count positive changes in replica counts, including at the start of the day.

With shared transfer bandwidth and period-averaged serving capacity, start times within a period can affect when replicas become ready. In three of 24 dynamic runs at 20 GPUs per site on BurstGPT, a node adds six 70B replicas in one period. At 1\,GB/s, the six transfers take at least 840\,s and the last replica needs another 173\,s for initialization. Thus the earliest completion of the batch is 1,013\,s, longer than the 900\,s period. The cases are day 20 at 40\,ms and day 35 at 30 and 40\,ms. Such loads can carry over beyond the capacity loss represented in the period model.

On the first ServeGen day at six GPUs per site, relaxing the routing budget with both 10\,ms placements fixed reduces the static cloud bill by \$68.06 and the dynamic cloud bill by \$27.67. This comparison changes routing while retaining each schedule's ready capacity.

For these dates, solver bounds bracket the change in mean optimal placement savings from 10 to 40\,ms in dollars per day. These intervals are $[-12.80,-1.11]$ and $[0.45,0.64]$ for the smaller and larger BurstGPT fleets, and $[-27.23,-24.09]$ and $[-1.52,-1.35]$ for ServeGen.

From 10 to 40\,ms, mean placement savings fall by \$6.72 per day at eight GPUs per site on BurstGPT and by \$26.14 per day at six GPUs per site on ServeGen. The change is negative on four of six BurstGPT days and four of five ServeGen days. Omitting any single date leaves the mean change negative for both traces. The smaller ServeGen fleet's static cloud bill falls by \$64.08 per day over the full relaxation, compared with \$35.81 per day under dynamic placement. Between 30 and 40\,ms, static cloud charges change little and dynamic cloud charges fall further on both smaller fleets, so mean placement savings rise again.

At 20 GPUs per site on BurstGPT, static placement already serves 99.22\% of GPU work at the edge at 10\,ms. Widening the budget to 40\,ms sends another 154.78 GPU-hours per day across regions and cuts its cloud bill by \$0.06 per day. Electricity and carbon together account for \$0.38 of the \$0.54 per day increase in placement savings. The larger ServeGen fleet serves virtually all GPU work at the edge from 20\,ms onward, leaving little cloud cost for either policy to avoid. At the larger fleets, the 10-to-40\,ms change is negative on three of six BurstGPT days and two of five ServeGen days. Omitting the most influential date for each trace reverses the sign of the mean, yielding $-\$0.35$ per day on BurstGPT and changing ServeGen from $-\$1.50$ to \$0.09 per day.

The network study's \path{p1_protocol.json} specifies the 88 date--fleet--budget cases. The \path{run_placement_value_validation.py} script runs them with \path{--network-sweep}, and \path{report_network_budget_sensitivity.py} computes the paired metrics from the policy-day ledger.

\begin{table}[t]
\caption{Mean paired daily savings in dollars and percent. Cloud cost, edge compute, and instance loads give hindsight static/dynamic values.}\label{tab:network_budget}
\centering\footnotesize\setlength{\tabcolsep}{2.5pt}
\resizebox{\columnwidth}{!}{%
\begin{tabular}{@{}lrrrrrr@{}}
\toprule
\textbf{Trace} & \textbf{GPUs/site} & \textbf{ms} & \textbf{Saving (\$, \%)} & \textbf{Cloud (\$)} & \textbf{Edge (\%)} & \textbf{Loads/day}\\
\midrule
BurstGPT & 8 & 10 & 88.93/14.72 & 260.17/168.91 & 92.24/95.06 & 5.00/50.33\\
 & 8 & 20 & 83.72/15.01 & 209.09/124.17 & 93.87/96.47 & 3.17/47.83\\
 & 8 & 30 & 79.85/14.16 & 204.78/123.63 & 94.02/96.47 & 3.67/51.50\\
 & 8 & 40 & 82.21/14.62 & 204.72/121.54 & 94.02/96.55 & 2.67/48.83\\
 & 20 & 10 & 10.88/2.90 & 29.03/23.89 & 99.22/99.35 & 21.83/38.83\\
 & 20 & 20 & 11.02/2.88 & 28.97/23.70 & 99.22/99.36 & 15.17/31.00\\
 & 20 & 30 & 11.27/2.97 & 28.97/23.66 & 99.22/99.36 & 15.33/31.33\\
 & 20 & 40 & 11.42/3.01 & 28.97/23.66 & 99.22/99.36 & 15.33/32.50\\
\midrule
ServeGen & 6 & 10 & 48.77/20.69 & 100.84/50.48 & 97.25/98.65 & 5.40/25.00\\
 & 6 & 20 & 23.11/11.86 & 44.80/21.21 & 98.81/99.45 & 0.80/18.20\\
 & 6 & 30 & 19.60/9.87 & 36.76/16.79 & 99.05/99.57 & 2.60/21.60\\
 & 6 & 40 & 22.63/11.21 & 36.76/14.67 & 99.05/99.62 & 1.40/12.20\\
 & 9 & 10 & 3.78/2.63 & 3.81/1.03 & 99.90/99.97 & 6.80/13.00\\
 & 9 & 20 & 2.17/1.65 & 0.11/0.02 & 100.00/100.00 & 1.60/6.00\\
 & 9 & 30 & 2.21/1.68 & 0.11/0.05 & 100.00/100.00 & 2.40/7.20\\
 & 9 & 40 & 2.28/1.73 & 0.11/0.03 & 100.00/100.00 & 2.20/7.00\\
\bottomrule
\end{tabular}}
\end{table}

\subsection{Placement Savings on ServeGen}\label{subsec:eval_extended}
We fit one multiplier per model group on the first three ServeGen days and replay the next 11 at six GPUs per node without daily renormalization or smoothing. Dynamic placement uses the current processed-period rate. The static comparators fix one mix from either previous-day or full test-day demand. The paired daily median savings are 24.53\% over previous-day static and 19.22\% over hindsight static. Dynamic placement is cheaper than hindsight static on 9 of 11 test days.

\subsection{Safeguard Diagnostics}\label{subsec:eval_algo}
Table~\ref{tab:safeguard} uses Synthetic seed 42, Azure May 14, 2024, WildChat November 6, 2024, and BurstGPT relative day 31. The exact-data and forecast variants in the table use 10\% slack. The forecast replay observes the current period and constructs energy forecasts by perturbing realized future inputs. The a posteriori allowance can exceed daily operating cost. Timings cover the controller and its block-bound solves.

\subsection{Placement, Look-Ahead, and Dispatch}\label{subsec:eval_factor}
Table~\ref{tab:factor} reports paired mean cost and request-coverage changes when individual mechanisms are removed from the full controller. On Synthetic, fixing the instances for the day is the most expensive ablation because the active model rotates through the day. On BurstGPT, hourly plans based on yesterday are especially costly. They change compositions during the day but can reserve the wrong model for a burst. Removing storage raises energy-related costs on both traces, with little change in the share of requests served.

\begin{table}[t]
\caption{Paired mean cost increases (\%) and changes in request coverage (percentage points) when mechanisms are removed.}\label{tab:factor}
\centering\footnotesize\setlength{\tabcolsep}{3pt}
\begin{tabular}{@{}lrrrr@{}}
\toprule
& \multicolumn{2}{c}{\textbf{Synthetic}} & \multicolumn{2}{c}{\textbf{BurstGPT}}\\
\cmidrule(lr){2-3}\cmidrule(lr){4-5}
\textbf{Removed} & Cost & Served & Cost & Served\\
\midrule
Dynamic model instances & $+392.78$ & $-39.41$ & $+41.41$ & $-2.70$\\
Online re-placement$^\dagger$ & $+7.26$ & $-1.13$ & $+348.93$ & $-21.69$\\
Look-ahead ($W{=}1$) & $+8.89$ & $+0.49$ & $+9.93$ & $-0.50$\\
Battery & $+11.43$ & $+0.11$ & $+16.13$ & $-0.07$\\
\bottomrule
\multicolumn{5}{@{}l}{\footnotesize $^\dagger$Replaced by previous-day hourly planning.}\\
\end{tabular}
\end{table}

\noindent\textbf{\textit{Storage boundaries.}} The battery-free ablation sets the battery's initial charge, capacity, and power limits to zero for both policies. Appendix~\ref{app:operational_controls} reports a separate nine-day control with daily state-of-charge restoration. The initial-reserve comparison excludes the cost of acquiring and replenishing the prescribed initial charge.

\subsection{Controlled Demand-Composition Experiments}
\label{subsec:controlled_composition}

In the fixed-start replay of Fig.~\ref{fig:fixed_start}, only the test-day demand is transformed, while the historical demand used for initialization remains unchanged. The dynamic MILP is warm-started with the feasible static solution.

For each demand-share condition, let $L_s,U_s$ and $L_d,U_d$ denote certified lower and upper bounds on the optimal static and dynamic costs, respectively. Since the dynamic feasible set contains the static feasible set, the optimal dollar savings satisfy
\begin{align}
\max\{0,L_s-U_d\}
\le C_s^\star-C_d^\star
\le U_s-L_d,
\end{align}
where $C_s^\star$ and $C_d^\star$ denote the corresponding optimal costs. A positive difference between the lower bound under original shares and the upper bound under fixed shares certifies an increase in optimal placement savings for that day. Table~\ref{tab:fixed_start} reports the paired results. We independently verify the common starting state, demand-volume preservation, and physical feasibility of the schedules.

\begin{table}[t]
\caption{Median paired daily percentage savings over feasible hindsight static placement. Certified counts days with a solver-certified increase in optimal dollar savings under original shares.}\label{tab:fixed_start}
\centering\footnotesize\setlength{\tabcolsep}{3pt}
\begin{tabular}{@{}lrrrr@{}}
\toprule
Trace & GPUs/node & Fixed shares & Original shares & Certified \\
\midrule
BurstGPT & 8 & 5.48\% & 26.42\% & 11/12 \\
ServeGen & 6 & 3.82\% & 27.44\% & 9/10 \\
\bottomrule
\end{tabular}
\end{table}

A separate archived fleet sweep also transforms the historical demand used for initialization. Within each experimental configuration, both hindsight schedules share the same starting state. The rolling-horizon controller observes the current-period mean demand and uses persistence forecasts for subsequent periods. Its median daily cost exceeds that of hindsight static in all nine BurstGPT configurations, illustrating that potential placement savings need not translate into achievable savings under limited demand information.

\section{Controller Implementation and Runtime}
\label{app:controller_details}

\subsection{Controller Implementation}
\label{subsec:controller_implementation}

\noindent\textbf{\textit{Forecasting protocol.}}
Demand forecasts follow the previous-day profile scaling in Section~\ref{subsec:rh}, with a denominator floor of $10^{-6}$\,req/s to prevent division by zero. Electricity price, carbon intensity, and renewable generation forecasts follow a prescribed error model rather than a trained forecaster. Each future value is the realized value multiplied by $1+\sigma_{\mathrm f}\sqrt{t'-t}\,z$, where $z\sim\mathcal N(0,1)$ is drawn per node and future period and redrawn at each decision epoch, and $\sigma_{\mathrm f}=3\%$, $5\%$, and $25\%$, respectively. Forecasts are floored at zero (prices at a small positive value). Perturbations are centered on the realized series before truncation, and all policies on a day share the same draws. First-period decisions are implemented with the modeled loading losses.

A practical deployment requires advance demand estimates or lagged observations. Section~\ref{subsec:past_only} evaluates placement using only demand reported before each decision, with an additional per-node GPU allocation floor.

\noindent\textbf{\textit{Block budgets and historical schedules.}}
Algorithm~\ref{alg:prep} summarizes the block-budget and day-ahead computations. The inherited-start problem retains the actual battery state, model instance counts, and remaining holding times; its feasible incumbent defines the budget. The free-start relaxation supplies a certified lower bound for the performance certificate. For the two-timescale variant, each hourly planning problem inherits the preceding hour's end state. Setting $c^{\mathrm{dev}}=0$ recovers the default objective.

\begin{algorithm}[t]
\caption{Block budgets and day-ahead schedules}\label{alg:prep}
\begin{algorithmic}[1]
\small
\Require Block forecasts, inherited state $\bxi_B$, nonnegative slack $\delta_B$; optional planning trace $\Lambda_{\mathrm{plan}}$
\For{each block $B$, at its start}
  \State Solve the block problem from $\bxi_B$; let $\hat U_B$ be a feasible incumbent cost
  \State Solve the free-start relaxation; let $\hat L_B$ be its certified lower bound
  \State $\beta_B\gets\hat U_B+\delta_B$; $\hat\alpha_B\gets\hat U_B-\hat L_B$
\EndFor
\For{each planning hour $h$} \Comment{two-timescale variant}
  \State $r_h^{\mathrm{sched}}\gets$ solution of the hourly planning problem on $\Lambda_{\mathrm{plan}}$ from the inherited planning state, with instance counts constant within $h$
  \State Update the planning state
\EndFor
\end{algorithmic}
\end{algorithm}

\noindent\textbf{\textit{Implementation size.}}
In the homogeneous H100 evaluation, four nodes, three models, and $W=6$ give 72 nonfixed model instance-count variables and 144 binary indicators. The implementation also creates variables for zero-inventory GPU types and dependent GPU counts, resulting in a larger raw solver model.

\subsection{Runtime Analysis}\label{subsec:eval_runtime}

Across the four original workloads, mean controller runtimes range from 30 to 57\,s per simulated day, with a maximum observed daily runtime of 72\,s. Measurements use an Intel Core i7-11700KF CPU on Windows, with three concurrent cases. Each of the 76 replay days contributes its measured controller wall time divided by 96 periods, yielding mean amortized runtimes of 0.31--0.60\,s per 15-minute period across workloads. Timing includes scenario initialization, forecasting, model construction, optimization, and state updates, but excludes initial shared scenario preparation, validation, and reporting. These measurements quantify amortized controller overhead rather than individual-window runtime or per-request inference latency.

\section{Operational Robustness Checks}\label{app:operational_controls}

\noindent\textbf{\textit{Past-only replay.}} The replay uses the raw request timestamps of BurstGPT and WildChat and the released ServeGen rate curves, separately from the original processed cohort. One scale per model slot is fitted on three training days, and a full day separates training and testing. Test days are 43 BurstGPT, 10 WildChat, and 10 ServeGen days. Three BurstGPT and three WildChat days were used in an earlier pilot that motivated the capacity floor; they are excluded, leaving 40, 7, and 10 reported days. Excluding the two smoke-test days changes the floor's medians by at most 2.25 percentage points in the past-only cases and 3.62 points including observed-period cases. Fleets are eight and 15 (BurstGPT), seven (WildChat), and six (ServeGen) GPUs per node.

\noindent\textbf{\textit{Demand and information.}} We draw minute arrivals from a Poisson distribution using a centered one-hour average of the BurstGPT and WildChat trace rates or the released ServeGen rates. Controllers observe the generated arrivals. At decision minute $s_t$, placement uses the mean arrival rate over $[s_t-d-15,s_t-d)$ and the previous-day profile, carrying forward bins not yet reported. For each trace and delay, training-day error selects among persistence, previous-day ratios clipped to $[0.5,2]$ or $[0.25,4]$, and the mean of persistence and the $[0.5,2]$ forecast. Persistence is selected in every Poisson cell. The oracle condition gives the realized current-period mean. Energy forecasts keep the simulated forecast-error scenario.

\noindent\textbf{\textit{Dispatch.}} Given the instances loaded in a period, including the loading loss, routing, cloud offload, and energy are re-solved on the realized period demand. Minute arrivals are then routed by a maximum flow under the mean-delay budget; overflow beyond a minute's capacity is charged at the cloud price less the edge energy it would have used. No request queue is modeled.

\noindent\textbf{\textit{Policies.}} All policies share hold times, loading, fees, battery, and initial state. Previous-day static and hindsight static fix one composition for the day. Dynamic is the controller of Section~\ref{sec:algorithm}. The capacity floor adds, for every window period and node, the constraint that allocated GPUs are at least the previous-day static plan's; it never became infeasible. A hedged variant multiplies the demand forecast by the 80th percentile of the realized-to-forecast rate ratio on the training days, clipped to $[1,3]$. The forecast-aware autoscaler works per connected component of the region--node graph $D_{i,j}^{m_0}\le\bar L$, as in reactive autoscaling, with a 1\,$\mu$s tolerance. It targets the peak forecast over the hold time, grants GPUs by cloud cost avoided per GPU, adds an instance only when forecast avoided cost covers the load fee and lost serving, keeps idle instances while GPUs are free, and executes the nearest feasible target with ties broken on the forecast.

Table~\ref{tab:past_only} isolates the effect of the capacity floor at the common 15-minute delay.

\begin{table}[t]
\caption{Capacity floor with 15-minute reporting delay and Poisson arrivals. Entries are paired median daily savings over previous-day static (\%).}\label{tab:past_only}
\centering\footnotesize\setlength{\tabcolsep}{4pt}
\begin{tabular}{@{}lrrrr@{}}
\toprule
Trace & GPUs/node & Days & No floor & With floor\\
\midrule
BurstGPT & 8 & 40 & $-60.56$ & 20.09\\
BurstGPT & 15 & 40 & $-68.92$ & 11.28\\
WildChat & 7 & 7 & $-25.67$ & 17.08\\
ServeGen & 6 & 10 & $-40.70$ & 17.50\\
\bottomrule
\end{tabular}
\end{table}

\noindent\textbf{\textit{Robustness.}} As a stress test, BurstGPT and WildChat demand is the trace's own minute counts scaled by the training factor, so each logged request stands for hundreds of modeled requests and minute noise is far larger; ServeGen uses its released curve without Poisson sampling. Savings shrink on BurstGPT and WildChat: at $d=0$ the floor saves 7.6\% and 6.1\% on BurstGPT at eight and 15 GPUs per node, 11.1\% on WildChat, and 22.8\% on ServeGen. At $d=15$ with scaled counts and nominal loading, direct comparisons with forecast autoscaling give the floor a 4.53\% saving on the summed WildChat bill and a 0.56\% paired daily median saving. On BurstGPT at 15 GPUs per node the floor's summed bill is 2.22\% higher and its paired daily median saving is near zero. Unconstrained dynamic beats static on at most two of 40 BurstGPT days at any past-only delay. Doubling engine startup time leaves the floor's $d=15$ saving on BurstGPT at 15 GPUs per node at 11.7\% (11.3\% nominal); the floor loads a mean of about ten instances per day, so this tests loading only weakly. On 20 and 32 BurstGPT days and all WildChat and ServeGen days, replacing the floor by the full fleet changes savings by a median paired difference of at most 4.1 points. A \$1 per GPU-hour charge in planning and accounting was tested on two to six days per trace at $d=15$. Unconstrained control then beats previous-day static by a median 29--31\% on BurstGPT and 26\% on WildChat and is cheaper than the floor on both; on the two ServeGen days the floor is 1.9 points cheaper. The floor still beats static in all four trace--fleet cases.

\noindent\textbf{\textit{Checks.}} All 8,028 trajectories, and 1,252 autoscaler trajectories rerun after its tie-break was changed from realized to forecast demand (reported medians change by at most 0.22 points), pass cost reconstruction and physical checks. Sixteen sampled runs reproduce exactly. Raising arrivals after the reporting cutoff tenfold leaves every probed placement unchanged, and an independent minute-level linear program reproduces the overflow costs. Three design changes were made on two smoke-test days before the full run: aligning the forecast with the observation time, keeping idle autoscaler instances, and selecting the forecaster on training days.

\noindent\textbf{\textit{Matched retention study.}} We replay both adaptive policies with and without the prior-day allocation floor at reporting delays of zero and 15 minutes. The floor counts all allocated GPUs, including those being loaded. Joint planning imposes it throughout its window, and autoscaling imposes it in the first period of target repair. Both policies satisfy it in execution. The 12 BurstGPT and 10 ServeGen test days start independently from the loaded previous-day static mix. Each pair shares the forecast selected on the training days, the minute arrivals, the loading parameters, and the grid-only dispatcher. Nominal arrivals use Poisson sampling. The stress tests use scaled BurstGPT minute counts, unsampled ServeGen rates, or doubled engine startup time. The audit reconstructed costs and ready capacity for all 792 policy-day results. All replica loads finished within their starting period.

\noindent\textbf{\textit{Cost by model.}} Each hourly bill sums minute-level cloud and grid costs and charges the load fee when a load begins. We sum the paired hourly differences across the same test days for Table~\ref{tab:hourly_delay_cost}. Under nominal arrivals and a 15-minute lag, paired-day 95\% bootstrap intervals for median savings over autoscaling include zero on all four fleets. On ServeGen at six GPUs per node, joint planning saves \$142.42 in 7B cloud charges, incurs \$109.92 more in 34B cloud charges, and pays \$15.20 more in load fees. Increasing the lag from zero to 15 minutes reduces the 70B cloud savings by \$80.52 on BurstGPT at eight GPUs per node and \$50.03 on ServeGen at six GPUs per node.

\begin{table*}[t]
\caption{Common executed GPU floor and 15-minute delay. Hours compare joint planning with forecast autoscaling. Gross saving and extra cost sum the corresponding hourly differences. Net percentage uses the autoscaler's total bill. Daily median uses paired daily percentages.}\label{tab:hourly_delay_cost}
\centering\footnotesize\setlength{\tabcolsep}{4pt}
\begin{tabular}{@{}llrrrrrrr@{}}
\toprule
Trace, GPUs/node & Replay & Days & Lower/higher hours & Gross saving (\$) & Extra cost (\$) & Net saving (\$) & Net (\%) & Daily median (\%)\\
\midrule
BurstGPT, 8 & Nominal & 12 & 134/60 & 192.60 & 130.65 & 61.95 & 2.09 & 3.81\\
BurstGPT, 8 & Trace counts & 12 & 126/115 & 241.36 & 313.23 & $-71.86$ & $-0.96$ & 0.00\\
BurstGPT, 8 & Slower startup & 12 & 131/64 & 215.46 & 147.51 & 67.95 & 2.25 & 4.69\\
BurstGPT, 15 & Nominal & 12 & 136/37 & 64.38 & 169.41 & $-105.03$ & $-3.29$ & $-1.38$\\
ServeGen, 6 & Nominal & 10 & 150/60 & 192.49 & 174.66 & 17.82 & 1.08 & $-0.45$\\
ServeGen, 6 & Released rates & 10 & 146/59 & 186.82 & 177.08 & 9.75 & 0.60 & $-2.06$\\
ServeGen, 6 & Slower startup & 10 & 152/59 & 185.75 & 177.07 & 8.68 & 0.52 & $-1.59$\\
ServeGen, 9 & Nominal & 10 & 65/45 & 8.17 & 93.56 & $-85.40$ & $-5.70$ & $-0.84$\\
\bottomrule
\end{tabular}
\end{table*}

\begin{table*}[h]
\caption{Three predetermined days per trace. Costs and offloaded compute fractions are across-day means. Savings are paired daily medians over static.}\label{tab:battery_boundaries}
\centering\footnotesize\setlength{\tabcolsep}{7pt}
\begin{tabular}{@{}llrrrrr@{}}\toprule
Trace & Storage regime & Dynamic cost (\$) & Static cost (\$) & Dynamic offload (\%) & Static offload (\%) & Saving (\%)\\\midrule
BurstGPT & Initial reserve & 207.84 & 271.59 & 1.92 & 3.74 & 30.87\\
BurstGPT & Daily restoration & 232.87 & 289.82 & 2.10 & 3.74 & 28.25\\
BurstGPT & No battery & 256.87 & 302.31 & 2.41 & 3.74 & 19.64\\
WildChat & Initial reserve & 88.62 & 158.31 & 0.60 & 2.59 & 4.24\\
WildChat & Daily restoration & 96.99 & 166.74 & 0.60 & 2.59 & 3.83\\
WildChat & No battery & 103.15 & 172.86 & 0.61 & 2.59 & 4.55\\
ServeGen & Initial reserve & 99.56 & 270.56 & 0.88 & 5.26 & 23.89\\
ServeGen & Daily restoration & 107.08 & 278.02 & 0.88 & 5.26 & 22.98\\
ServeGen & No battery & 114.59 & 284.60 & 0.91 & 5.26 & 22.51\\
\bottomrule\end{tabular}\end{table*}

\noindent\textbf{\textit{Delayed hardware sweep.}} The hardware sweep uses unsmoothed BurstGPT minute counts scaled by constants fitted on training days. The scale factors are shared across all test days. The reporting lag is 15 minutes. All policies start from the previous-day static mix, computed from data available one hour before midnight and warmed before the replay. The adaptive policies share the training-selected forecast and the execution floor described above. We retain the grid-only tariffs, routing constraints, and serial weight transfer and startup used in the matched retention study. Twelve instance loads finish after the period in which they start. The dispatcher excludes each copy until it is ready. Across 180 policy-days, independent checks reconstruct costs and edge shares, check hold and fleet limits, and verify common starting allocations. Mutating demand after selected report cutoffs leaves the forecasts unchanged.

\begin{table}[t]
\caption{BurstGPT fleet sweep with delayed reports. Edge work is mean daily edge-served compute, with days reaching 95\% in parentheses (12 tested). Savings are paired daily medians over previous-day static.}\label{tab:delayed_hardware}
\centering\footnotesize\setlength{\tabcolsep}{3pt}
\begin{tabular}{@{}rrrrrr@{}}
\toprule
& \multicolumn{3}{c}{Edge work (\%)} & \multicolumn{2}{c}{Cost saving (\%)} \\
\cmidrule(lr){2-4}\cmidrule(l){5-6}
GPUs/node & Static & Joint & Autoscale & Joint & Autoscale \\
\midrule
12 & 91.77 (2) & 91.75 (4) & 92.33 (3) & 0.18 & 4.22 \\
13 & 91.98 (3) & 92.15 (4) & 93.17 (4) & 3.79 & 9.32 \\
15 & 92.39 (4) & 92.67 (4) & 93.95 (5) & 1.14 & 9.56 \\
17 & 92.39 (4) & 92.63 (4) & 94.12 (6) & 2.32 & 10.74 \\
19 & 92.39 (4) & 92.68 (4) & 94.24 (6) & 1.97 & 11.65 \\
\bottomrule
\end{tabular}
\end{table}

\noindent\textbf{\textit{Equal-occupancy replay.}} Both policies start from the same previous-day composition and constrain each node to exactly eight of the twelve installed GPUs throughout the planning and repair windows. They share a time-of-day forecast with a 15-minute reporting lag, the serial loader, and minute dispatch. The fourfold loading profile quadruples transfer bandwidth and quarters engine startup time. We flag a period when the total variation distance between the current forecast bin's model shares of GPU work and those of any later bin in the 90-minute forecast window reaches 0.15. Bins with zero predicted work are omitted.

A discovery sweep varied occupancy, load fee, and forecast rule. Table~\ref{tab:equal_occupancy_sensitivity} uses the same seasonal forecast and flags 32 of 576 periods in each six-day group. The standard-speed, \$0.10 comparison reuses the original reserved dates as a fee sensitivity. At fourfold speed and a \$1 fee, joint planning cost \$356.62 and forecast autoscaling cost \$396.12 across the same 32 periods of the reserved group. In discovery, joint planning cost \$0.82 more over the 32 periods identified by the same rule. At the standard speed and fee, most of the full-day saving in the reserved group came from lower cloud charges.

\begin{table}[t]
\caption{Joint planning savings over forecast autoscaling at equal occupancy (\% of autoscaler's summed bill). Flags select forecast model-mix shifts.}\label{tab:equal_occupancy_sensitivity}
\centering\footnotesize\setlength{\tabcolsep}{3pt}
\begin{tabular}{@{}lrrrrr@{}}
\toprule
 & & \multicolumn{2}{c}{Discovery} & \multicolumn{2}{c}{Reserved}\\
\cmidrule(lr){3-4}\cmidrule(l){5-6}
Speed & Fee (\$) & Flagged & Full days & Flagged & Full days\\
\midrule
$1\times$ & 0.10 & $-1.05$ & $-0.97$ & 4.31 & 2.78\\
$1\times$ & 1.00 & $-0.31$ & $-0.23$ & 6.92 & 0.93\\
$4\times$ & 1.00 & $-0.24$ & $-1.81$ & 9.97 & 2.54\\
\bottomrule
\end{tabular}
\end{table}

\noindent\textbf{\textit{Same-state case replay.}} We selected this BurstGPT discovery state retrospectively at $4\times$ loading speed and a \$1 fee. At 15:15 on day 35, joint planning moves ten GPUs away from 70B, whose realized workload required the equivalent of 29 GPUs against a forecast of 16. We score the recorded decisions and a branch holding the inherited mix for three periods, using the same realized minute arrivals, per-node GPU counts, and loading parameters. The recorded decisions cost \$59.87 and retaining the inherited placement cost \$29.09. Retention saves \$20.77 in cloud charges and \$10 in loading fees. Edge GPU-work coverage rises from 73.1\% to 85.6\%, while request coverage falls from 59.1\% to 35.1\%.

\noindent\textbf{\textit{Update-interval replay.}} We use ten released ServeGen test days in order and repeat them three times at their stored rates. Placement, hold timers, and pending loads carry across days and repetitions. Both policies start from the same previous-day allocation and share a per-node execution floor. The joint plan enforces it throughout its window, while autoscaling enforces it at the first period of target repair. Grid tariffs are held at their first-day levels throughout the replay. Each decision uses the mean rate over the 15 minutes ending 15 minutes before the update and repeats it in the planner without a growth factor. We hold the planner's look-ahead at 90 minutes for all update intervals. Once selected, a composition remains in place until the next update, including when the update interval exceeds the planning window. The load fee stays at \$0.10 per instance and minute dispatch continues throughout. Table~\ref{tab:cadence} reports the full replay totals. Edge compute is the fraction of all offered GPU work served at the edge. At nine GPUs per node and 15-minute updates, joint planning saves \$117.51 in grid charges and pays \$61.40 more in loading fees. Its larger cloud bill comes mainly from 70B and 34B.

With nine GPUs per node, the autoscaler's two-hour policy carries its first-cycle mix into the last two cycles and lowers the full-replay bill (Fig.~\ref{fig:cadence}).

\begin{table}[t]
\caption{ServeGen update-interval replay. Each cell gives joint placement / forecast autoscaling over 30 days.}\label{tab:cadence}
\centering\footnotesize\setlength{\tabcolsep}{3pt}
\resizebox{\columnwidth}{!}{%
\begin{tabular}{@{}lrrrrr@{}}
\toprule
GPUs/node & Minutes & Cost (\$) & Cloud (\$) & Loads & Edge compute (\%)\\
\midrule
6 & 15 & 5235.01 / 4753.33 & 2561.70 / 2121.48 & 839 / 199 & 97.61 / 98.02\\
6 & 60 & 5906.22 / 4825.83 & 3275.21 / 2202.71 & 415 / 101 & 96.95 / 97.95\\
6 & 120 & 6669.38 / 4955.18 & 4051.45 / 2335.02 & 270 / 82 & 96.22 / 97.82\\
6 & 240 & 7174.33 / 5380.56 & 4566.63 / 2765.18 & 188 / 51 & 95.74 / 97.42\\
\addlinespace
9 & 15 & 5574.93 / 4598.42 & 1756.58 / 723.95 & 628 / 14 & 98.36 / 99.33\\
9 & 60 & 6399.68 / 4653.00 & 2619.95 / 782.21 & 347 / 14 & 97.56 / 99.27\\
9 & 120 & 7525.47 / 4111.86 & 3746.81 / 280.43 & 268 / 7 & 96.51 / 99.74\\
9 & 240 & 8091.93 / 4155.50 & 4321.37 / 324.42 & 194 / 7 & 95.97 / 99.70\\
\bottomrule
\end{tabular}}
\end{table}

\noindent\textbf{\textit{Battery and loading controls.}} Before these runs, we selected the first, middle, and last day of each original BurstGPT and WildChat cohort and of the ServeGen test cohort. The nine days use their original preprocessing and an observed-current-period protocol separate from the past-only replay. Demand, fleet, model inventory initialization, forecasts, and physical constraints are matched within each comparison. Historical composition planning uses the same initial energy forecast as dynamic control. The no-battery control disables storage and starts at zero SoC; the other two regimes share the same initial SoC. Daily restoration imposes $B_j^{T+1}=B_j^0$ and remaining-day charging/discharging reachability bounds in truncated windows, rather than restoring SoC at every window end. All daily targets are met within the fixed feasibility tolerance.

The loading control doubles calibrated engine startup times or reduces shared load bandwidth from 1 to 0.5\,GB/s, retaining the \$0.10 load fee. The nominal 70B/34B/7B load times of 313/142/113\,s become 486/250/212\,s and 453/176/127\,s, respectively. Reduced bandwidth changes both lost serving capacity and the aggregate byte budget for simultaneous additions. All per-instance load-time parameters stay below the 900\,s period; this does not establish completion times under concurrent loading. The trajectories add up to 14 instances at one node in one period and use up to 98.2\% of its byte budget. Startup parameters reuse the testbed calibration, whereas shared bandwidth and simultaneous transfer accounting are model assumptions; multi-period completion and contention within a loader queue are outside the model. Mean dynamic cost rises under both stresses on each trace, although individual-day outcomes and medians need not be monotone after reoptimization.

\begin{table}[!htbp]
\caption{Median paired saving over static (\%) under loading stress on the same predetermined three days per trace.}\label{tab:physical_loading}
\centering\footnotesize\begin{tabular}{@{}lrrr@{}}\toprule
Loading & BurstGPT & WildChat & ServeGen\\\midrule
Nominal & 30.87 & 4.24 & 23.89\\
Startup $\times2$ & 23.40 & 4.47 & 22.35\\
Bandwidth $\times0.5$ & 27.89 & 5.04 & 20.16\\
\bottomrule\end{tabular}\end{table}

The past-only, storage, and loading studies remain separate from the original 11,244 trajectories. Independent checks reconstruct costs, instance additions, service shares, and physical feasibility; observation-cutoff and future-input mutation checks also cover calibration, historical profiles, and initialization. All failure records and adverse outcomes are retained. The refined hardware comparison separately adds the 12-day WildChat static nine-GPU point and six service-matched anchor runs; those anchors do not reproduce every energy-cost trajectory exactly.

\end{document}